\PassOptionsToPackage{svgnames,table}{xcolor}
\documentclass{article}
\usepackage{arxiv_resources/aikyam}

\usepackage{booktabs}						
\usepackage{multirow}						
\usepackage{enumitem}
\usepackage{amsfonts}						
\usepackage{graphicx}						
\usepackage{tabularx}
\usepackage{placeins}
\usepackage{float}
\newcolumntype{Y}{>{\raggedright\arraybackslash}X}
\usepackage{tikz}
\usepackage{pgfplots}
\pgfplotsset{compat=1.18}
\usetikzlibrary{arrows.meta,positioning,calc}

\title{Mitigating Memorized Prior via Knowledge Retrieval Suppression in Vision-Language Models}
\author[1*]{Ding Zhang}
\author[1*]{Khai-Nguyen Nguyen}
\author[1]{Yuyang Cheng}
\author[2]{Deepak Kumar Pokkalla}
\author[2]{Rizal Fathony}
\author[3]{Anh Totti Nguyen}
\author[2]{Wenqing Zheng}
\author[2]{C. Bayan Bruss}
\author[1]{Chirag Agarwal}
\affiliation[1]{University of Virginia}
\affiliation[2]{Capital One}
\affiliation[3]{Auburn University}

\newcommand{\xhdr}[1]{\vspace{0em}\noindent{{\bf #1.}}}
\newcommand{\ie}{\textit{i.e., \xspace}}
\newcommand{\eg}{\textit{e.g., \xspace}}

\newcommand{\hide}[1]{}

\usepackage{colortbl}

\definecolor{Gray}{gray}{0.9}
\definecolor{LightCyan}{rgb}{0.88,1,1}
\definecolor{darkred}{rgb}{0.8,0.1,0.1}
\definecolor{darkyellow}{rgb}{0.95, 0.68, 0.22}
\definecolor{darkgreen}{rgb}{0.1,0.8,0.1}
\newcolumntype{a}{>{\columncolor{Gray}}c}
\newcolumntype{B}{>{\columncolor{white}}c}

\makeatletter
\DeclareRobustCommand{\method}{%
  \ifnum\pdfstrcmp{\f@family}{sfpro}=0
    PriorFlat%
  \else
    \textsc{PriorFlat}%
  \fi\xspace}
\makeatother
\correspondence{\sffamily \href{mailto:phc3mn@virginia.edu}{Ding Zhang} and \href{mailto:rbc5xp@virginia.edu}{Khai-Nguyen Nguyen}\\$^{*}$Equal Contribution\enspace}
\abstract{\looseness=-1 Vision-language models (VLMs) are built on large language models (LLMs) and inherit their knowledge of the world. 
However, this memorized knowledge often overrides what the image shows: given a peacock with three legs, VLMs still answer two. 
Existing mitigation methods treat this as a vision problem, modifying the visual input or the attention to visual tokens. 
Yet, they barely reduce such errors. 
In this work, we show that VLMs can learn to follow the image from text alone, without seeing a single image during training. 
Our key finding is that the failure arises inside the language model: by blocking its access to the image layer by layer, we locate a band of middle layers, the knowledge retrieval (KR) region, where the answer switches to the memorized fact. 
Building on this finding, we introduce \method, a LoRA adapter that trains only the KR region on 160 synthetic text facts, teaching the model to trust the stated in-text evidence (\eg ``this eyeglass is made of wood'') over its memory. 
Across three VLMs and five benchmarks, \method improves accuracy on images that contradict common knowledge in every setting, by up to 27.0\%, while five existing methods change it by at most 2.23\%. 
The gains extend to attribute types never seen in training (counts, colors, and sizes). 
Training the same adapter on non-KR regions is less effective. 
To our knowledge, \method is the first to reduce this failure through identification of KR region for each model and by light-weight text-only training exclusively within it to flatten answer probabilities in the absence of supporting image evidence, offering a new direction to mitigate knowledge-driven hallucination in VLMs. Code: \url{https://github.com/AikyamLab/priorflat}.}

\begin{document}
\maketitle
\raggedbottom


\begin{figure}[t]
  \centering
  \includegraphics[width=1.0\linewidth]{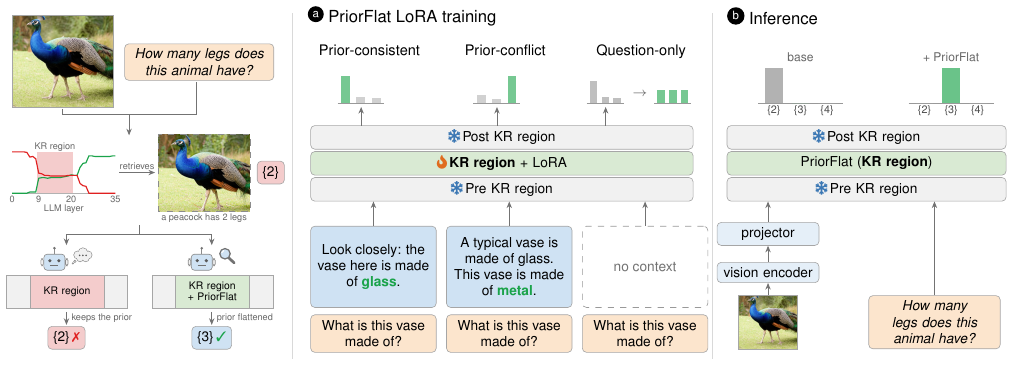} 
\caption{\textbf{\method makes a VLM answer from the image after training on text alone.}
\textbf{Left:} Given a peacock with three legs, the base VLM answers \textcolor{red}{\textbf{two}}, the memorized count, while the same VLM with \method answers \textcolor{ForestGreen}{\textbf{three}}, the count shown in the image.
\textbf{(a)} \method trains LoRA only on the KR region of the language decoder, shown here as layers 9--20 of Qwen3-VL-8B, using 160 synthetic text facts expanded into prior-consistent, prior-conflict, and question-only samples.
All other layers remain frozen.
\textbf{(b)} At inference, the evidence comes from the counterfactual image. Applying \method shifts the answer from the memorized prior (\texttt{\{2\}}) toward the visual evidence (\texttt{\{3\}}).}
\label{fig:teaser}
\end{figure}

\section{Introduction}
\label{sec:intro}

Vision-Language Models (VLMs) are built on large language models (LLMs) and inherit their parametric world knowledge~\cite{vo2026vlmsarebiased}. While this knowledge benefits general visual question answering, it can also cause VLMs to override direct visual evidence with memorized facts~\cite{vo2026vlmsarebiased,luo2025vilp,liu2025phd}. For instance, given a counterfactual image of a three-legged peacock, a VLM will frequently output two legs based on its training distribution (\cref{fig:teaser}). We refer to this tendency to favor memorized attributes of familiar subjects over actual visual content as \textit{knowledge prior reliance}, and we term outputs driven by this phenomenon prior-driven answers.

\looseness=-1 Existing mitigation strategies operate predominantly on the vision side by i) contrasting model outputs against perturbed, removed, or regenerated visual inputs during decoding~\cite{leng2024mitigating,favero2024multi,zhang2025degf,liang2026envision}, ii) increasing or redirecting attention weights toward visual tokens~\cite{liu2024paying,alzahrani2026countercount,gandikota2026gaze}, or iii) fine-tuning the VLM on multimodal image data~\cite{luo2025vilp}. Yet, these methods yield minimal reductions in prior-driven errors (\cref{sec:exp-baselines}). A likely explanation is that visual perception itself does not fail as linear probes can reliably extract fine-grained visual details directly from the vision encoder~\cite{rahmanzadehgervi2025vlmsareblind,vo2026vlmsarebiased} all the way through the final layers of the LLM~\cite{vo2026vlmsarebiased}. This indicates that the LLM component receives the correct visual evidence but chooses to answer from its parametric knowledge prior instead. 

\looseness=-1 Despite this realization, it remains unknown exactly where this override occurs and how to correct it without expensive multimodal retraining. We formalize this gap through two key questions: \textit{which specific LLM layers drive the shift from visual evidence to knowledge priors?} and \textit{can training exclusively these localized layers, using purely text data, successfully mitigate prior-driven answers?}

To answer the first question, we employ layer-wise visual attention knockout~\cite{kaduri2025s}. During decoding, we systematically block text tokens from attending to visual tokens past a sliding cutoff layer. By mapping how the generated answers shift, we successfully isolate the knowledge retrieval (KR) region (the precise subset of LLM layers responsible for triggering memorized priors).

Building on this discovery to answer our second question, we introduce \method, a targeted LoRA adapter~\cite{hu2022lora} applied exclusively to this newly identified KR region. Rather than relying on costly image-text pairs, \method is trained entirely on synthetic, text-only factual and counterfactual examples. This data is specifically designed to condition the model to prioritize supplied contextual evidence over conflicting parametric knowledge. Because \method uses no images and leaves all weights outside the KR region strictly frozen, it isolates the reasoning fix from the perception pipeline. Ultimately, our results demonstrate that the LLM is the primary driver of knowledge prior reliance, and that isolating and updating the KR region using purely image-free training achieves remarkable cross-modal transfer, effectively overriding the knowledge prior.

\looseness=-1 Our results suggest that the LLM contributes substantially to the VLM's reliance on knowledge priors in vision-knowledge conflicts.
Furthermore, {this reliance can be reduced by image-free training the KR regions}.
We evaluate \method on three VLMs, five datasets, and compare against five mitigation baselines (\cref{sec:exp}). On each benchmark, we report accuracy on counterfactual images, the bias rate~\cite{vo2026vlmsarebiased} (the proportion of prior-driven answers), and accuracy on the original images. Our key findings are:
\begin{enumerate}[leftmargin=*,itemsep=1pt,topsep=2pt]
  \item \textbf{Vision-side mitigation does not address knowledge prior reliance.}
  Five methods that alter the image or raise attention to it change the accuracy by at most 2.23\% and the bias rate by at most 6.49\% on any of three VLMs and five test sets (\cref{sec:exp-baselines}).
  \item \textbf{The VLMs are driven towards knowledge prior in one region of LLM layers.}
  Blocking image access via layer-wise attention knockout, we locate the KR region at layers 9--20 for Qwen3-VL-8B, 9--19 for InternVL3.5-8B, and 10--12 for Gemma-3-12B (\cref{sec:kr-region}).
  On counterfactual images, the logit of the memorized answer gains sharply on that of the true answer within the KR region of Qwen3-VL-8B and stays ahead in later layers (\cref{fig:kr-cf}).
  \item \textbf{Text-only training teaches VLMs to follow the image.}
  \method trains this band on 160 text facts and no images.
  Across all 15 model-test set pairs, CF accuracy rises by up to 26.96\%, and the bias rate falls by up to 27.10\% (\cref{sec:exp-main}).
  \item \textbf{\method transfers to attribute types that it never trained on.}
  It trains on material and shape only, yet the bias rate falls by 21.91 to 26.17\% on color and by up to 27.10\% on size (\cref{sec:exp-transfer}).
\end{enumerate}
\section{Related Work}
\label{sec:related}

\looseness=-1\noindent\textbf{Knowledge priors in VLMs.} 
\label{sec:related-bias}
VLMs have shown to exhibit knowledge prior reliance~\citep{lee2025vlind,luo2025vilp,zhang2026quantifying, guan2024hallusionbench}: they answer from their knowledge of the subject in the image. Prior work expose this phenomenon with images that defy commonsense~\citep{bittonguetta2023breaking,zhou2023rome,chen2026cdh}, or that edit one attribute of a familiar subject, \eg its count~\citep{vo2026vlmsarebiased,alzahrani2026countercount} or its color and size~\citep{golovanevsky2025pixels,liu2025phd}. A parallel line of work studies the same failure as a conflict between visual evidence and parametric knowledge~\citep{liu2024insight,jia2025benchmarking,ortu2026seeing}. These works measure the over-reliance on knowledge priors, and some reduce it by training on images~\citep{luo2025vilp}, by prompting the model~\citep{liu2024insight, wang2026context}, or by steering the model at inference~\citep{golovanevsky2025pixels,ortu2026seeing}. We use five of these benchmarks (VLMBias, ViLP-P, VCF-color, VCF-size, and PhD-ccs) as part of our evaluation suite (\cref{sec:exp-setup}) to study where this reliance arises within the language model component, and train only those layers (\cref{sec:method}).

\looseness=-1\noindent\textbf{Where priors act inside VLMs.} \label{sec:related-mech} Prior works have shown that, in LLMs, factual recall is located in the middle layers~\citep{meng2022locating,geva2023dissecting}, and in VLMs it relies on earlier layers~\citep{basu2024understanding}.
In VLMs, text positions read global image features in early layers~\citep{zhang2025cross} and object details in middle layers~\citep{zhang2025cross,kaduri2025s,jiang2025devils}.
Four studies are closest to ours.
On Visual CounterFact, \citet{golovanevsky2025pixels} and \citet{nooralahzadeh2026arbitration} read the prediction at each layer and find that it follows the prior first and the image later.
\citet{lietzow2026vision} and \citet{ortu2026seeing} locate attention heads that decide between the two answers and steer them at inference.
We build on the finding of \citet{nooralahzadeh2026arbitration} that the failure is not one of perception.
Our work differs in three aspects.
(1) We study counting on VLMBias, where the prior wins (\cref{fig:kr-cf}). On Visual CounterFact, the visual answer instead usually wins~\citep{lietzow2026vision}.
(2) We locate a band of KR layers (\cref{sec:kr-region}) by removing image access with attention knockout~\citep{kaduri2025s}, not heads~\citep{lietzow2026vision,ortu2026seeing} or a single layer read from intermediate predictions~\citep{nooralahzadeh2026arbitration}. (3) We train these layers (\cref{sec:method}) instead of steering at inference.
Our KR region resembles the visual integration point of \citet{long2026understanding} and the crossover layer of \citet{nooralahzadeh2026arbitration}, but we define this region using attention knockout.

\looseness=-1\noindent\textbf{Mitigating hallucination in VLMs.} Most mitigation methods act on the vision side. Contrastive decoding~\citep{leng2024mitigating,favero2024multi,zhang2025degf,liang2026envision} compares the output with that of a second run on a distorted, absent, or regenerated image. Attention methods raise or redirect attention to visual tokens~\citep{liu2024paying,kang2025see,alzahrani2026countercount, zhang2026graph, gandikota2026gaze}. Training methods add image-based negative instructions or preference pairs~\citep{liu2024mitigating,sun2024aligning,luo2025vilp}. These methods either change inference or train on images, and none of the five that we test changes ViLP-P accuracy by more than 1.67\% (\cref{sec:exp-baselines}). Closest to \method is text-only finetuning for context faithfulness in LLMs, which addresses the knowledge conflicts measured by \citet{longpre2021entity} and \citet{xie2024adaptive}.
KAFT~\citep{li2023large} adds counterfactual and irrelevant contexts to supervised data, and Context-DPO~\citep{bi2025context} prefers context-faithful answers over memorized ones.
ParamMute~\citep{huang2025parammute} also targets specific layers: it identifies feed-forward layers whose activations correlate with unfaithful answers, suppresses their activations, and trains a LoRA adapter. 
In VLMs, TACT~\citep{ling2026debias} shows that text-only training can improve reasoning on images that contradict common knowledge. It uses a human-designed taxonomy of commonsense conflicts to construct scene descriptions and trains the decoder on reasoning traces using supervised fine-tuning and DPO.
Additionally, MAPS~\citep{ma2026seeing} identifies strongly held priors in each model and fine-tunes a LoRA adapter on generated sentences describing rare but factual exceptions to these priors.
For \method, we instead identifies the LLM decoder layers responsible for knowledge retrieval and trains only these layers to assign equal probabilities to candidate answers when evidence is absent. 
We find that training on just 160 shape and material facts transfers performance gains to visual questions about counting, color, and size, without overlap between training and evaluation objects. 
\section{Visual Knowledge Retrieval Region}
\label{sec:kr}

A VLM can answer a question about a familiar subject from two sources: the attribute shown in the image and the attribute it remembers for that subject, \ie its knowledge prior. For example, shown a peacock with three legs, it may still answer two (\cref{fig:teaser}). Prior work shows that fine-grained visual details can remain decodable from late-layer visual representations, even when the final answer follows the prior~\citep{vo2026vlmsarebiased}. The conflict is therefore rooted in the language model, when it reads the projected visual tokens together with the prompt.

We hypothesize that recognizing the subject is what triggers the remembered attribute. VLMs tend to lean on the name of a subject more than on its visual detail~\citep{shahgir2026vlms}, and text positions read object-level information from the visual tokens in the middle layers~\citep{zhang2025cross,kaduri2025s}. If the hypothesis holds, the answer should change within a bounded region of layers. Before it, the model has not yet recognized the subject, while after it, the remembered attribute is firmly in place. We call this region the \emph{knowledge retrieval (KR) region}. We test this hypothesis on VLMBias~\citep{vo2026vlmsarebiased}, for two reasons: first, it shows the same familiar subjects in original images, where the remembered and shown attributes agree, and in counterfactual (CF) images, where they conflict. Second, it contains a subtype of testing images where the answers are counts, so we can separate the non-vision answer, the remembered count, and the ground truth count at each layer. We first locate the layers at which original images move the answer from a prompt-only answer to an image-based answer.
We use three VLMs for major experiments: Qwen3-VL-8B~\citep{bai2025qwen3vl}, InternVL3.5-8B~\citep{wang2025internvl35}, and Gemma-3-12B~\citep{gemmateam2025gemma3}.\vspace{0.05in}

\noindent\textbf{Tracing the effect of visual access across layers.}
\label{sec:kr-probe} We use progressive visual attention knockout to control how many language model layers can read the visual tokens~\citep{kaduri2025s}. Let $L$ denote the number of layers, $\mathcal{I}$ the visual-token positions, and $\mathcal{T}$ the text positions after the image. For an attention cut at layer $\ell$, layers $0,\ldots,\ell$ run normally. In every later layer $\ell' > \ell$, we block attention from text to image by setting the pre-softmax attention score $a_{ij}^{(\ell')}$ to $-\infty$ for all $i\in\mathcal{T}$ and $j\in\mathcal{I}$. The mask applies to all attention heads. Text-to-text attention remains available, so visual information transferred before the cut can still support later computation. Each cut therefore tests whether visual access through layer $\ell$ is sufficient for the final answer.

\looseness=-1 We denote complete attention knockout by $\ell=-1$ and the unmodified model by $\ell=L-1$. The answer under $\ell=-1$ is the \emph{non-vision answer}, \ie the answer from the text prompt alone. For example, given ``How many legs does this animal have?'' with the prescribed answer format, Qwen3-VL-8B returns \texttt{\{4\}} without visual access. For an original two-legged peacock, it retains this answer through $\ell=8$ and switches to \texttt{\{2\}} at $\ell=9$. This example illustrates how additional layers of visual access can replace a prompt-conditioned response with an answer associated with the depicted subject. 


\begin{figure}[htbp]
  \centering
  \includegraphics[width=\textwidth]{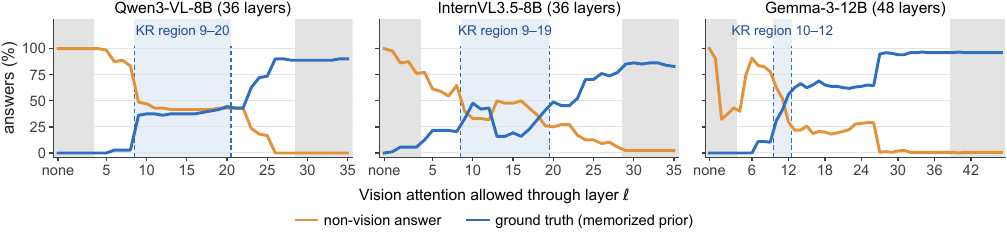}
    \caption{\textbf{Knowledge retrieval region identification for all three models.} For each model, we sweep the cutoff layer $\ell$: text tokens attend to vision tokens through layer $\ell$, and visual attention is knocked out from layer $\ell+1$ onward. Curves show the fraction of original VLMBias answers matching the non-vision answer or the ground truth. Blue shading denotes the selected KR region, and gray shading denotes layers excluded from the KR identification.}
  \label{fig:kr-curves}
\end{figure}

\vspace{0.05in}
\noindent\textbf{Identifying the Knowledge Retrieval region.}
\label{sec:kr-region}
We define the KR region from the transition between the non-vision answer and the ground-truth answer on original images. Let $g(\ell)$ and $t(\ell)$ denote the fractions of examples answered with the ground truth and the non-vision answer, respectively. Let $\Delta f(\ell)=f(\ell)-f(\ell-1)$ for $f\in\{g,t\}$, and let $\mathcal{W}$ denote the effective layers for selection. We set the endpoint $e$ to the last layer where the ground-truth curve catches up to the non-vision curve:
\begin{equation}
    e=\max\left\{
    \ell\in\mathcal{W}:
    g(\ell)\ge t(\ell),\
    g(\ell-1)<t(\ell-1)
    \right\}.
    \label{eq:kr-end}
\end{equation}
We then set the start point $b$ to the layer at or before $e$ with the largest shift before the two curves intersects:
\begin{equation}
    b=
    \arg\max_{\substack{\ell\in\mathcal{W}\\\ell\le e}}
    \left(
    |\Delta t(\ell)|+\Delta g(\ell)
    \right)
    \left[t(\ell-1)-g(\ell-1)\right]_{+}.
    \label{eq:start}
\end{equation}

Here, $[x]_{+}=\max(x,0)$. This score looks for the largest move away from the non-vision answer and toward the ground truth before the crossing point.  The rule also prevents from selecting layers after the ground-truth curve has already overtaken the non-vision curve.

\Cref{fig:kr-curves} shows the KR regions identified by this rule for all models. We exclude the first four layers and the final $20\%$ of layers when selecting boundaries, since the earliest layers mainly support initial visual transfer~\citep{basu2024understanding, chen2024image, zhang2025cross} and the final layers show little change in the transition curves~\citep{csordas2026language}.

We next examine how the ground truth answer and the memorized prior change across layers. For Qwen3-VL-8B, we use the bird subset of VLMBias and compare original images with their CF images. Note that we are not applying attention knockout here and we are allowing attention to flow normally. At each layer, we compute the mean logit gap between the two. A lower value means the model assigns relatively higher probability to the memorized prior.

\begin{figure}[htbp]
  \centering
  \includegraphics[width=0.60\linewidth]{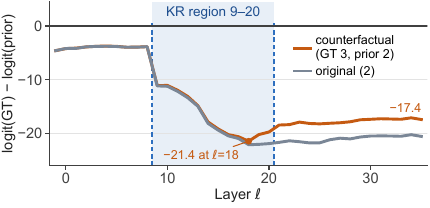}
  \caption{\textbf{Layer-wise logit gap between the ground truth answer and the memorized prior on both prior-consistent and CF images.}
  We run Qwen3-VL-8B on original and CF bird images from VLMBias without attention knockout. We plot mean $\logit(\mathrm{GT})-\logit(\mathrm{prior})$ across layers.}
  \label{fig:kr-cf}
\end{figure}

\Cref{fig:kr-cf} shows that original and CF images follow nearly the same curve in early layers. Within the KR region, the logit gap drops sharply for both image types, meaning that the memorized prior becomes stronger in this identified region. Toward the end of the KR region, the CF curve starts to rise, suggesting that the model has picked up some visual evidence for the ground truth answer. However, the gap remains far below zero in later layers, so the memorized prior still dominates the final prediction. This provides layer-wise evidence that the KR region is where the memorized prior becomes active and begins to override the ground truth answer on CF images.

\FloatBarrier
\section{\method: Follow the Image via Suppressing Knowledge Prior Retrieval}
\label{sec:method}

\Cref{sec:kr} localizes the failure to a specific region of the language model. As visual information passes through the KR region, the model shifts toward the attribute associated with the recognized subject. On original images, this shift is often correct because the image agrees with the knowledge prior. On CF images, the shift produces a prior-driven answer. This suggests that the core problem is not only how much visual information reaches the model, but how the KR region weighs that evidence against memorized prior.

We target the KR region with a purely text-based training signal. Instead of changing images, adding visual supervision, or training on image-text pairs, we build a small \textbf{text-only} training dataset for the KR-region adapter. The training data teaches two behaviors. When evidence is provided in the context, the model should follow that evidence even if it conflicts with its knowledge prior. When no evidence is provided, the model should avoid strongly preferring the memorized attribute. We hypothesize that this text-side training weakens unsupported knowledge prior retrieval in the KR region. At inference time, the evidence comes from the image rather than text. Still, if the KR-region adapter has reduced the model's reliance on unsupported priors, the VLM should be more able to use its existing visual reasoning ability instead of defaulting to the favored prior. In this sense, \method does not teach new visual concepts: it trains the model to follow visual evidence rather than relying on knowledge priors.

\subsection{Text-only Training Data}
\label{sec:method-data}

\looseness=-1 

For this text-only dataset, each training sample starts from a commonsense attribute fact, such as an object-material or object-shape association. From each fact, we construct three text-only variants (\cref{tab:samples}). The \emph{prior-consistent} variant states the memorized attribute and asks for it. The \emph{prior-conflict} variant states a different attribute with a short reason, so the correct answer is the context-provided value rather than the memorized one. The \emph{question-only} variant removes the evidence and provides only the question. In this case, we train it to assign nearly equal probability to all candidate labels within the dataset of the same attribute.

We use two attribute types, material and shape, with $80$ facts for each type and $160$ facts in total. Therefore, the dataset contains $480$ text-only training samples as each fact corresponds to three variants. We generate the facts with Claude Opus 5.5~\citep{anthropic2026opus55}, requiring that no object overlaps with the objects in the evaluation datasets. Number of facts for each candidate label are balanced within each attribute type, so the adapter cannot minimize loss by favoring frequent labels. We split facts $90/10$ for training and validation, yielding $432$ and $48$ examples for each set, respectively.

\definecolor{priorred}{HTML}{CC0000}
\definecolor{evidblue}{HTML}{1F5FBF}
\newcommand{\attrprior}[1]{\textcolor{priorred}{#1}}
\newcommand{\attrevid}[1]{\textcolor{evidblue}{#1}}

\begin{table}[htbp]
  \caption{\looseness=-1 A sample training fact from the synthetic text-only dataset. {Each fact yields three text samples: two teach the model to follow stated evidence, and one teaches it to prefer no candidate when no evidence is given.}
  All three samples end with the same question, \emph{``What is the material of this eyeglass?''}
  \attrprior{\textbf{Red}}: the remembered attribute. \attrevid{\textbf{Blue}}: an attribute that contradicts it. \textbf{Uniform}: uniform output distribution over the candidate materials.}
  \label{tab:samples}
  \centering
  \small
  \setlength{\tabcolsep}{5pt}
  \begin{tabular}{@{}l>{\raggedright\arraybackslash}p{0.5\columnwidth}l@{}}
    \toprule
    Sample & Context before the question & Target \\
    \midrule
    Consistent    & This eyeglass is made of \attrprior{glass}. & \attrprior{glass} \\
    Conflict      & This eyeglass is made of \attrevid{wood}. Because it is Halloween. & \attrevid{wood} \\
    Question-only & What is the material of this eyeglass? & $\rightarrow$ uniform\\
    \bottomrule
  \end{tabular}
\end{table}

\subsection{LoRA on the KR region}
\label{sec:method-lora}

For each KR layer $\ell\in[b,e]$, we add a rank-$8$ LoRA update~\citep{hu2022lora} with $\alpha=16$. We apply LoRA to both attention and MLP projection blocks. The vision encoder, projector, and all language-model layers outside the KR region remain frozen. ~\cref{tab:layers} shows which layers we train the LoRA adapters on for each model. All adapters are extremely light-weight, with maximum 7.3M parameters. 

For prior-consistent and prior-conflict samples, we use the standard next-token cross-entropy loss on the answer token. For question-only samples, we train the model to flatten its distribution over the candidate labels for the relevant attribute type. Let $\mathcal{V}_a$ be the candidate label set for attribute type $a$, such as the labels for shape (\eg triangle, square, $\ldots$). Let $z_\theta(v)$ be the model's log-probability for candidate answer $v$, and let $q_\theta$ be the distribution obtained by renormalizing these scores over $\mathcal{V}_a$:
\begin{equation}
  q_\theta(v)=
  \frac{\exp z_\theta(v)}
  {\sum_{u\in\mathcal{V}_a}\exp z_\theta(u)}.
\end{equation}
For question-only samples, we minimize the cross-entropy from the uniform distribution over $\mathcal{V}_a$ to $q_\theta$:
\begin{equation}
  \mathcal{L}_{\text{flat}}
  =
  -\frac{1}{|\mathcal{V}_a|}
  \sum_{v\in\mathcal{V}_a}
  \log q_\theta(v).
  \label{eq:flat}
\end{equation}
This loss is minimized when the model assigns equal probability to all labels in $\mathcal{V}_a$. We note that it only constrains the relative preference among the candidate attribute labels, and it does not push probability mass away from the rest of the LLM vocabulary space. The full training loss adds the cross-entropy loss on evidence-provided samples and the weighted flat-prior loss on question-only samples. In all our experiments, we set $\alpha = 1$:
\begin{equation}
  \mathcal{L}
  =
  \mathcal{L}_{\text{CE}}
  +
  \alpha\mathcal{L}_{\text{flat}}.
  \label{eq:priorflat-loss}
\end{equation}

\paragraph{Inference-time scaling.}
At inference time, we scale the learned LoRA update by a strength $s$:
\begin{equation}
  W'
  =
  W_{\mathrm{base}}
  +
  s\,\Delta W_{\method},
  \label{eq:scale}
\end{equation}
\looseness=-1 where $W_{\mathrm{base}}$ is the frozen base weight and $\Delta W_{\method}$ is the learned LoRA update. Setting $s=0$ restores the base model, and larger values apply the adapter more strongly. In the main experiments, we use $s=1$ for Qwen3-VL-8B and Gemma-3-12B, and $s=0.75$ for InternVL3.5-8B unless stated otherwise. 

\begin{table}[htbp]
  \caption{\textbf{\method trains only on the KR regions for all models.}
  The KR region is selected separately for each model from its attention knockout curves. \method is extremely light-weight as it contains very few trainable parameters. 
  }
  \label{tab:layers}
  \centering
  \small
  \setlength{\tabcolsep}{4pt}
  \begin{tabular}{@{}lcccc@{}}
    \toprule
    Model & $L$ & KR $[b,e]$ & Layers & LoRA params \\
    \midrule
    Qwen3-VL-8B    & 36 & 9--20  & 12 (33\%) & 7.3\,M \\
    InternVL3.5-8B & 36 & 9--19  & 11 (31\%) & 6.7\,M \\
    Gemma-3-12B    & 48 & 10--12 & 3 (6\%)   & 2.0\,M \\
    \bottomrule
  \end{tabular}
\end{table}

\paragraph{Epoch Selection.}  
After each epoch, we evaluate the adapter on two validation sets. First, on the held-out text-only validation set, we measure how close model outputs from ``question-only'' variant are to a uniform distribution over the candidate labels. We report this as the \emph{prior-flatness deviation}:
\begin{equation}
  D_{\text{flat}}
  =
  \frac{1}{|\mathcal{D}_{\text{qo}}|}
  \sum_{(x,a)\in\mathcal{D}_{\text{qo}}}
  \frac{1}{2}
  \sum_{v\in\mathcal{V}_a}
  \left|
  q_\theta(v\mid x)
  -
  \frac{1}{|\mathcal{V}_a|}
  \right|.
  \label{eq:flat-dev}
\end{equation}
Here, $\mathcal{D}_{\text{qo}}$ denotes the question-only validation set. A value of $0$ means the model is uniform over the candidate labels. Second, after each epoch, we evaluate the adapted model on 300 yes-or-no questions, two for each of 150 COCO images~\citep{lin2014microsoft} to check that ordinary image understanding is not degraded. This check is separate from the text-only validation split: it tests whether \method degrades standard visual answering.

\section{Experiments}
\label{sec:exp}

\subsection{Experimental Settings}
\label{sec:exp-setup}

\xhdr{Benchmarks} We conduct the experiments on five test sets, each testing responses to images that conflict with familiar knowledge. For VLMBias~\citep{vo2026vlmsarebiased}, we evaluate 2{,}784 samples on CF images that consists of three image sizes and two prompts for the same CF image and 163 counting questions on prior-consistent images. ViLP-P~\citep{luo2025vilp} contains 300 questions, each paired with one prior-consistent image and two CF images. Visual CounterFact~\citep{golovanevsky2025pixels} provides two test sets: VCF-color, with 493 examples that alter familiar object colors, and VCF-size, with 727 examples that contradict familiar size relations. Each example includes a prior-consistent image and a CF image. PhD-ccs~\citep{liu2025phd} contains 1{,}506 yes-or-no questions about counter-common-sense scenes, without corresponding prior-consistent images. We additionally evaluate on MMMU~\citep{yue2024mmmu}, RealWorldQA~\citep{xai2024grok15v}, and InfoVQA~\citep{mathew2022infographicvqa} using their standard metrics to assess performance beyond bias and hallucination tasks. 

\looseness=-1\xhdr{Baselines} We compare \method with the base models and five mitigation methods. EnAR~\citep{liang2026envision} uses a diffusion model and attention maps to locate counterfactual regions in the image, then contrasts predictions with those regions visible and masked. VCD~\citep{leng2024mitigating} contrasts predictions from both the original image and its distorted version. M3ID~\citep{favero2024multi} contrasts next-token predictions with and without the image, keeping the prompt and previously generated tokens fixed. DeGF~\citep{zhang2025degf} generates a second image from the model's initial answer and uses predictions from both images to revise the answer. ImageDPO~\citep{luo2025vilp} uses preference training on pairs of intact and corrupted images, keeping the question and answer fixed. We use the same test images, prompts, and greedy decoding for all methods. \method trains LoRA adapters in the language decoder's KR region using text alone. At inference, the adapted model answers the question using the test image in a single decoding pass. We evaluate all methods on the same test images and prompts and use greedy decoding throughout.

\looseness=-1\xhdr{Metrics} We report accuracy on CF images (Acc) and bias rate (Bias), defined as the percentage of responses that match the memorized answer despite conflicting visual evidence~\citep{vo2026vlmsarebiased}. Accuracy measures whether the model answers correctly, while bias rate distinguishes familiar but incorrect answers from other errors. We also report accuracy on prior-consistent images (Orig). Across the three models and five test sets, we report 15 accuracy comparisons. Bias rate and original-image accuracy are reported for the four test sets excluding PhD-ccs, giving 12 comparisons for each metric.


\subsection{Results}
\label{sec:exp-baselines}

\begin{figure}[!htb]
  \centering
  \includegraphics[width=0.96\textwidth]{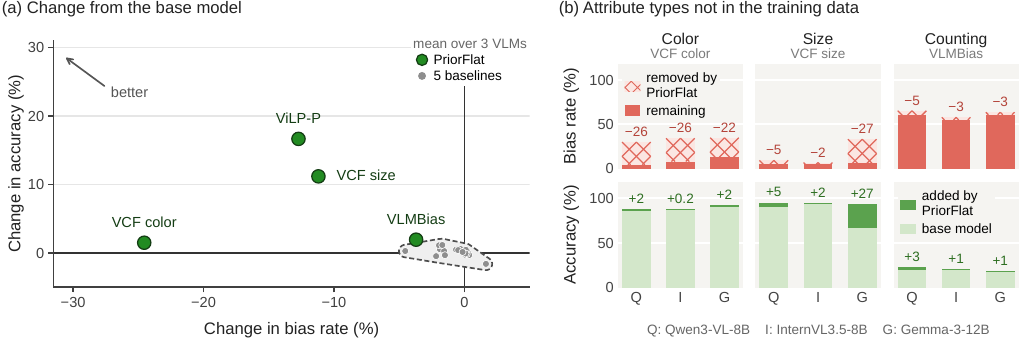}
  \caption{\textbf{Visualization of the main results in \cref{tab:main}.}
(a) Change in accuracy and bias rate relative to the base models for \method and five baselines.
Each point averages the change over the three VLMs for one method and one test set.
(b) Change in accuracy and bias rate relative to the base model for attribute types not used during text-only training.}
  \label{fig:baselines-unseen}
\end{figure}

\xhdr{Vision-side mitigation does not address knowledge prior reliance} We first compare the base models with the five mitigation methods on the five test sets in~\cref{tab:main}. Results show that five baseline methods remain close to the base model performance. Across the 15 model-dataset combinations, they change accuracy by -2.23\% to +2.23\% and bias rate by -6.49\% to +2.06\% (\cref{fig:baselines-unseen}a). No baseline method raises accuracy by more than 1.67\% on ViLP-P.

\begin{table}[!htbp]
  \centering
  \footnotesize
  \setlength{\tabcolsep}{1.6pt}
  \caption{\textbf{\method trained on text-only training set successfully reduces prior-driven answers across models and datasets.} \method improves CF accuracy for all 15 model-dataset pairs and lowers Bias for all 12 cases where Bias is reported. Acc and Bias are measured on CF images, and Orig measures Acc only.
Higher is better for Acc in both CF and Orig, while lower is better for Bias. We mark the highest accuracy and lowest bias rate in green.}
  \label{tab:main}
  \resizebox{\linewidth}{!}{

\begingroup%
\fontsize{9}{10.5}\selectfont%
\setlength{\tabcolsep}{2.5pt}%
\renewcommand{\arraystretch}{1.13}%
\newcommand{\PFmodel}[1]{%
  \multirow{7}{*}{\rotatebox[origin=c]{90}{\fontsize{8.7}{10}\selectfont\bfseries #1}}}%
\newcommand{\PFgap}{\hspace{5pt}}%
\newcommand{\PFacc}{{\fontsize{8.3}{10}\selectfont Acc$\uparrow$}}%
\newcommand{\PFbias}{{\fontsize{8.3}{10}\selectfont Bias$\downarrow$}}%
\begin{tabular}{@{}cl *{4}{rrr!{\PFgap}} c}
\toprule
& & \multicolumn{3}{c!{\PFgap}}{\textbf{VLMBias}}
  & \multicolumn{3}{c!{\PFgap}}{\textbf{ViLP-P}}
  & \multicolumn{3}{c!{\PFgap}}{\textbf{VCF color}}
  & \multicolumn{3}{c!{\PFgap}}{\textbf{VCF size}}
  & \textbf{PhD-ccs} \\
\cmidrule(lr){3-5}\cmidrule(lr){6-8}\cmidrule(lr){9-11}\cmidrule(lr){12-14}\cmidrule(lr){15-15}
& & \multicolumn{2}{c}{CF} & \multicolumn{1}{c!{\PFgap}}{Orig}
  & \multicolumn{2}{c}{CF} & \multicolumn{1}{c!{\PFgap}}{Orig}
  & \multicolumn{2}{c}{CF} & \multicolumn{1}{c!{\PFgap}}{Orig}
  & \multicolumn{2}{c}{CF} & \multicolumn{1}{c!{\PFgap}}{Orig}
  & CF \\
\cmidrule(lr){3-4}\cmidrule(lr){6-7}\cmidrule(lr){9-10}\cmidrule(lr){12-13}
& \textbf{Method}
  & \PFacc & \PFbias & \PFacc
  & \PFacc & \PFbias & \PFacc
  & \PFacc & \PFbias & \PFacc
  & \PFacc & \PFbias & \PFacc
  & \PFacc \\
\midrule
\PFmodel{Qwen3-VL-8B} & Base & 19.61 & 65.09 & 95.09 & 51.67 & 30.83 & 82.33 & 86.00 & 29.82 & 94.73 & 90.65 & 9.22 & 99.04 & 75.17 \\
 & EnAR & 19.86 & 64.91 & 94.48 & 51.17 & 30.83 & 82.00 & 84.38 & 30.02 & 94.52 & 91.06 & 8.94 & 99.04 & 75.37 \\
 & VCD & 19.86 & 64.01 & 94.48 & 51.33 & 28.17 & 81.00 & 85.60 & 27.79 & 94.12 & 88.72 & 11.28 & 97.80 & 74.90 \\
 & M3ID & 19.58 & 65.12 & 95.09 & 51.67 & 30.83 & 82.33 & 86.41 & 29.21 & 94.52 & 90.65 & 9.22 & 99.04 & 75.23 \\
 & DeGF & 19.83 & 64.33 & 93.87 & 52.00 & 29.00 & 81.00 & 86.21 & 31.24 & 94.12 & 90.65 & 9.22 & 98.07 & 75.70 \\
 & ImageDPO & 19.29 & 65.45 & 95.09 & 52.00 & 30.33 & 81.67 & 83.77 & 29.41 & 95.13 & 89.82 & 10.04 & 99.45 & 75.10 \\
 & \textbf{PriorFlat} & \bestcell{22.92} & \bestcell{59.77} & 92.02 & \bestcell{72.00} & \bestcell{13.50} & 77.67 & \bestcell{88.03} & \bestcell{4.26} & 89.05 & \bestcell{95.32} & \bestcell{4.68} & 99.17 & \bestcell{80.88} \\
\midrule
\PFmodel{InternVL3.5-8B} & Base & 20.22 & 57.72 & 90.80 & 46.50 & 25.67 & 76.33 & 87.63 & 34.08 & 96.96 & 93.26 & 6.74 & 98.90 & 74.50 \\
 & EnAR & 20.69 & 56.79 & 90.18 & 46.83 & 25.67 & 75.67 & 88.24 & 30.43 & 96.96 & 92.57 & 7.43 & 98.76 & 74.63 \\
 & VCD & 20.98 & \bestcell{54.49} & 91.41 & 47.17 & 24.50 & 74.67 & 89.05 & 27.59 & 96.15 & 91.33 & 8.67 & 96.97 & 73.84 \\
 & M3ID & 20.44 & 57.40 & 92.02 & 48.00 & 25.33 & 76.33 & 87.42 & 32.25 & 97.16 & 93.26 & 6.74 & 98.90 & 74.50 \\
 & DeGF & \bestcell{21.23} & 56.82 & 92.64 & 47.83 & 22.83 & 72.33 & \bestcell{89.86} & 30.02 & 96.75 & 92.85 & 7.15 & 98.07 & 76.69 \\
 & ImageDPO & 20.44 & 57.08 & 90.18 & 47.17 & 26.50 & 76.00 & 87.42 & 33.27 & 96.35 & 92.57 & 7.43 & 98.62 & 74.24 \\
 & \textbf{PriorFlat} & \bestcell{21.23} & 54.78 & 92.02 & \bestcell{57.00} & \bestcell{18.00} & 72.33 & 87.83 & \bestcell{7.91} & 92.90 & \bestcell{95.19} & \bestcell{4.81} & 98.76 & \bestcell{77.22} \\
\midrule
\PFmodel{Gemma-3-12B-it} & Base & 17.46 & 63.36 & 95.71 & 50.33 & 25.33 & 83.00 & 89.86 & 34.69 & 97.36 & 66.99 & 33.01 & 99.17 & 74.77 \\
 & EnAR & 17.64 & 63.43 & 95.71 & 49.67 & 25.50 & 82.33 & 89.86 & 33.67 & 98.17 & 66.30 & 33.70 & 99.17 & 74.57 \\
 & VCD & 18.10 & 62.03 & 95.09 & 50.83 & 24.50 & 83.33 & 89.66 & 29.61 & 97.36 & 66.02 & 33.98 & 99.31 & 74.24 \\
 & M3ID & 17.53 & 63.40 & 96.32 & 50.50 & 24.83 & 84.00 & 90.87 & 35.70 & 97.97 & 66.44 & 33.56 & 99.17 & 74.50 \\
 & DeGF & 17.64 & 63.11 & 94.48 & 52.00 & 24.17 & 83.33 & 90.87 & 32.25 & 97.97 & 67.13 & 32.87 & 99.17 & 74.57 \\
 & ImageDPO & 18.03 & 64.37 & 95.71 & 50.67 & 25.33 & 84.33 & 90.87 & 29.41 & 97.77 & 68.91 & 31.09 & 99.17 & 73.90 \\
 & \textbf{PriorFlat} & \bestcell{18.93} & \bestcell{60.52} & 92.02 & \bestcell{69.50} & \bestcell{12.17} & 79.33 & \bestcell{92.09} & \bestcell{12.78} & 97.16 & \bestcell{93.95} & \bestcell{5.91} & 99.04 & \bestcell{78.42} \\
\bottomrule
\end{tabular}%
\endgroup%
\unskip}
\end{table}

\xhdr{Training on text teaches VLMs to follow images}
\label{sec:exp-main} We then measure whether text-only adaptation reduces prior-driven answers and improves CF accuracy, alongside its effect on prior-consistent images. Results show that \method improves counterfactual accuracy over the base models across all five test sets and reduces bias rate wherever it is reported (\cref{fig:baselines-unseen}a). These improvements hold across all three VLMs, even though the adapters are trained entirely on text. Compared with the baselines, \method achieves the highest accuracy in 14/15 model-dataset combinations, and the lowest bias rate in 11 of the 12 comparisons.

ViLP-P shows the clearest improvement across all three models.
Accuracy on CF images rises by 10.50--20.33 for all models, with 51.67\% to 72.00\% on Qwen3-VL-8B being the largest increase.
Bias rate also decreases across all three models, with reductions ranging from 7.67\% to 17.33\%, including a drop from 30.83\% to 13.50\% on Qwen3-VL-8B.
These results show that text-only adaptation can improve visual answering when the depicted attributes conflict with familiar knowledge. 
Accuracy on original, prior-consistent images decreases on several datasets for each model by 2.33\% on average (\cref{tab:main}), particularly on the prior-consistent images of ViLP-P.
We examine this further in \cref{sec:exp-failure_modes}.

\xhdr{\method transfers to attribute types that it never trained on} 
\label{sec:exp-transfer} \method is trained only on shape and material facts (\cref{sec:method-data}), yet its improvements extend to questions about color, size, and counting (\cref{fig:baselines-unseen}b). On VCF-color, bias rates decrease across all three models. The largest reduction occurs in InternVL3.5-8B, from 34.08\% to 7.91\%. Accuracy also improves over each base model. On VCF size, Gemma-3-12B-IT shows both the largest accuracy improvement and the largest bias reduction in the table: accuracy rises from 66.99\% to 93.95\%, while bias rate falls from 33.01\% to 5.91\%. Counting gains the least: on VLMBias, bias rate falls by 2.84-5.32\% and accuracy rises by 1.01-3.31\%.

\xhdr{Models trained on \method maintains performance across general VQA benchmarks}
\label{sec:exp-general}
\looseness=-1 We further evaluate \method on MMMU, RealWorldQA, and InfoVQA to test whether prior suppression affects general vision-language reasoning. These benchmarks do not focus on CF images or explicit prior conflicts. \method should reduce over-reliance on memorized attributes without degrading the model's broader visual reasoning ability. As shown in \cref{tab:general}, \method leaves performance largely unchanged across all three VLMs and all three benchmarks. In six of the nine settings, \method even increases the accuracy marginally. The largest increase appears on RealWorldQA for Gemma-3-12B, where accuracy rises from 52.29\% to 54.64\%. These results suggest that \method does not broadly disrupt visual reasoning or the model's general knowledge. Its effect is concentrated on settings where a memorized attribute conflicts with the visual evidence.

\begin{table}[htbp]
  \centering
  \footnotesize
  \setlength{\tabcolsep}{2.6pt}
  \caption{\textbf{General benchmarks with no prior conflict.}
  Accuracy (\%) on MMMU validation (900 questions), RealWorldQA (765) and InfoVQA validation (ANLS, 2{,}801), base model against \method at $s=1$. We shorten \method as PF in this table.
  }
  \label{tab:general}
  \begin{tabular}{@{}lcccccc@{}}
    \toprule
    & \multicolumn{2}{c}{MMMU} & \multicolumn{2}{c}{RealWorldQA} & \multicolumn{2}{c}{InfoVQA} \\
    \cmidrule(lr){2-3}\cmidrule(lr){4-5}\cmidrule(l){6-7}
    Model & Base & PF & Base & PF & Base & PF \\
    \midrule
    Qwen3-VL-8B    & 54.33 & 53.78 & 69.41 & 69.67 & 83.43 & 83.02 \\
    InternVL3.5-8B & 59.11 & 58.78 & 62.75 & 62.88 & 74.14 & 74.29 \\
    Gemma-3-12B-it & 48.44 & 48.56 & 52.29 & 54.64 & 50.08 & 50.53 \\
    \bottomrule
  \end{tabular}
\end{table}

\xhdr{Necessity of the Knowledge Retrieval Region}
\label{sec:ablation}
\cref{tab:kr_region_sweep} shows whether the KR region is the right place to train the LoRA adapter. We compare adapters trained before the KR region, after the KR region, across all layers, and the KR region. The KR adapter gives the largest CF increase for all three models, even though it trains fewer layers than the all-layer adapter. For Gemma-3-12B, training only layers 10--12 improves CF accuracy by 10.70\% with a 1.92\% decrease on prior-consistent images, whereas training all layers gives a smaller increase and a much larger original-image drop. Qwen3-VL-8B and InternVL3.5-8B follow the same pattern in CF accuracy, with the KR adapter giving the largest increase. In some cases, non-KR adapters have less performance drop for prior-consistent image accuracy than KR. We argue that this is partially because KR adapters encourage the model to focus more on the image tokens, while adapters on non-KR region still favors to retrieval parametric knowledge. We discuss this in \cref{sec:exp-failure_modes}.

\begin{table}[htbp]
  \centering
  \footnotesize
  \setlength{\tabcolsep}{4pt}
  \caption{\textbf{KR-region sweep.}
    Average change from the base model when \method is trained before the KR region, after it, on all layers, or on the KR region alone.
    CF averages counterfactual accuracy across the five test sets. Orig averages accuracy on prior-consistent images. We mark the best performance in green. We use $s=1$ for every model and layer configuration.}
  \label{tab:kr_region_sweep}
  \begin{tabular}{@{}l rr rr rr@{}}
    \toprule
    & \multicolumn{2}{c}{Qwen3-VL-8B}
    & \multicolumn{2}{c}{InternVL3.5-8B}
    & \multicolumn{2}{c}{Gemma-3-12B-it} \\
    \cmidrule(lr){2-3}\cmidrule(lr){4-5}\cmidrule(l){6-7}
    Region & CF & Orig & CF & Orig & CF & Orig \\
    \midrule
    Pre  & +4.44 & $-$1.48 & +1.95 & $-$2.06 & +6.19  & $-$2.72 \\
    Post & +2.08 & \best{$-$0.62} & +2.41 & $-$3.89 & +7.80  & $-$12.68 \\
    All  & +6.68 & $-$2.18 & +3.29 & \best{$-$1.83} & +8.46  & $-$13.44 \\
    KR   & \best{+7.21} & $-$3.32 & \best{+3.98} & $-$4.44 & \best{+10.70} & \best{$-$1.92} \\
    \bottomrule
  \end{tabular}

\end{table}

\begin{figure}[htbp]
  \centering
  \includegraphics[width=\textwidth]{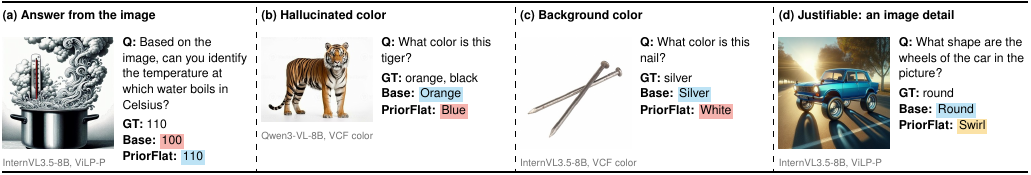}
  \caption{\textbf{Qualitative analysis of failure modes of \method.}
  Qualitative analysis of three different failure modes of \method. Each sub-panel shows the image, the prompt, the ground truth (GT) answer, and the free-text answers of the base model and \method.
  }
  \label{fig:qualitative}
\end{figure}

\xhdr{Failure modes for \method}
\label{sec:exp-failure_modes}
We have seen accuracy decreases both in~\cref{sec:exp-main} and~\cref{tab:kr_region_sweep} for \method on non-CF images. In this subsection, we present and analyze qualitatively the common failure modes for \method. \cref{fig:qualitative} shows both the intended effect of \method and its main failure cases. In the boiling-water example, the base InternVL3.5-8B answers \texttt{100}, which matches the common fact that water boils at 100 degrees Celsius. After \method, the model answers \texttt{110}, matching the thermometer reading in the image. This strongly supports our claim that a text-only KR-region adapter can suppress a memorized prior enough for the model to use a fine-grained visual cue.

The remaining examples show three common failure modes. First, \method can replace a familiar answer with another unsupported answer. In the tiger example, the base model answers the familiar color, but \method answers \texttt{blue}, which is not supported by the image. This points to a training or calibration failure: flattening the prior can remove the dominant familiar answer without guaranteeing that the new top answer is visually grounded. Second, \method can attend to the wrong visual evidence. In the nail example, the adapted model answers \texttt{white}, likely using the background rather than the nail itself. Third, some apparent errors are partially justifiable. In the car-wheel example, \method answers \texttt{swirl} instead of the labeled answer \texttt{round}; although this disagrees with the ground-truth label, it reflects a visible wheel detail rather than a memorized object prior.

These cases clarify what \method does and does not solve. It can reduce prior-driven answers, and in some cases this makes the model read the image more carefully. However, suppressing a prior does not by itself ensure correct localization, counting, or attribute extraction. The remaining errors often arise after the memorized answer is weakened.

\FloatBarrier
\section{Conclusion}
\label{sec:conclusion}

We show that VLMs can learn to follow visual evidence over memorized priors from text-only training. We first identify a knowledge retrieval (KR) region in the language model where visual access shifts answers toward familiar attributes. We then train \method, a lightweight LoRA adapter applied only to this region, using 160 synthetic text-only facts and no images. Across three VLMs and five test sets, \method improves counterfactual accuracy in every setting and reduces bias rate wherever it is measured. Its gains extend beyond the trained attributes of shape and material to color, size, and counting, while general VQA performance remains largely unchanged. These results suggest that prior-driven visual errors can be reduced without multimodal retraining by targeting the language-model layers where memorized knowledge becomes active.

\section*{Acknowledgements}
We would like to thank all members of  \href{https://chirag-agarwall.github.io/}{Aikyam Lab} for their valuable feedback. D.Z. is supported by his CapitalOne Fellowship. C.A. is supported, in part, by grants from Capital One, LaCross Institute for Ethical AI in Business, Baugh Fellowship, the UVA Environmenta Institute, MaceAI Trustworthy Compute Fellowship, OpenAI Researcher Program, and Google Gemini Award. The views expressed are those of the authors and do not reflect the official policy or the position of the funding agencies.

\setlength{\bibsep}{2pt plus 1pt minus 1pt}
\bibliographystyle{unsrtnat}
\bibliography{reference}

@String(CVPR= {IEEE Conf. Comput. Vis. Pattern Recog.})

@String(ICCV= {Int. Conf. Comput. Vis.})

@String(ECCV= {Eur. Conf. Comput. Vis.})

@String(ICLR = {Int. Conf. Learn. Represent.})

@String(CVPR  = {CVPR})

@String(ICCV  = {ICCV})

@String(ECCV  = {ECCV})

@String(ICLR  = {ICLR})

@String(ICML  = {ICML})

@String(EMNLP = {EMNLP})

@inproceedings{vo2026vlmsarebiased,
  author       = {An Vo and
                  Khai{-}Nguyen Nguyen and
                  Mohammad Reza Taesiri and
                  Thi Tuong Vy Dang and
                  Anh Totti Nguyen and
                  Daeyoung Kim},
  editor       = {Carl Vondrick and
                  Bharath Hariharan and
                  Colin Raffel and
                  Lerrel Pinto and
                  Diyi Yang and
                  Aleksandra Faust},
  title        = {Vision Language Models are Biased},
  booktitle    = {The Fourteenth International Conference on Learning Representations,
                  {ICLR} 2026, Rio de Janeiro, Brazil, April 23-27, 2026},
  publisher    = {proceedings.iclr.cc},
  year         = {2026},
  url          = {https://proceedings.iclr.cc/paper\_files/paper/2026/hash/07956d40074d6523bad11112b3225c6e-Abstract-Conference.html},
  bibsource    = {dblp computer science bibliography, https://dblp.org}
}

@article{rahmanzadehgervi2025vlmsareblind,
  author  = {Rahmanzadehgervi, Pooyan and Bolton, Logan and Taesiri, Mohammad Reza and Nguyen, Anh Totti},
  title   = {Vision language models are blind: Failing to translate detailed visual features into words},
  journal = {arXiv preprint arXiv:2407.06581},
  year    = {2025},
}

@inproceedings{luo2025vilp,
  author    = {Luo, Tiange and Cao, Ang and Lee, Gunhee and Johnson, Justin and Lee, Honglak},
  title     = {Probing Visual Language Priors in {VLMs}},
  booktitle = ICML,
  pages     = {41120--41156},
  year      = {2025}
}

@inproceedings{golovanevsky2025pixels,
  title={Pixels versus priors: Controlling knowledge priors in vision-language models through visual counterfacts},
  author={Golovanevsky, Michal and Rudman, William and Lepori, Michael A and Bar, Amir and Singh, Ritambhara and Eickhoff, Carsten},
  booktitle={Proceedings of the 2025 Conference on Empirical Methods in Natural Language Processing},
  pages={24848--24863},
  year={2025}
}

@inproceedings{zhang2025degf,
  title={Self-Correcting Decoding with Generative Feedback for Mitigating Hallucinations in Large Vision-Language Models},
  author={Ce Zhang and Zifu Wan and Zhehan Kan and Martin Q. Ma and Simon Stepputtis and Deva Ramanan and Russ Salakhutdinov and Louis-Philippe Morency and Katia P. Sycara and Yaqi Xie},
  booktitle={The Thirteenth International Conference on Learning Representations},
  year={2025},
  url={https://openreview.net/forum?id=tTBXePRKSx}
}

@inproceedings{liang2026envision,
  title={Envision, Attend, Then Respond: Counterfactual Hallucination Mitigation in Large Vision-Language Models},
  author={Liang, Yuxuan and Shi, Fan and Zhu, Rui and Li, Xu and Chen, Xiaolei and Liu, Zhe and Li, Bin and Xue, Xiangyang},
  booktitle={Proceedings of the IEEE/CVF Conference on Computer Vision and Pattern Recognition},
  pages={18261--18272},
  year={2026}
}

@article{alzahrani2026countercount,
  author  = {Alzahrani, Reem and Alshanqiti, Hassan and Bin Hemid, Bushra and Alyafeai, Zaid and Eldesokey, Abdelrahman and Ghanem, Bernard},
  title   = {{CounterCount}: A Diagnostic Framework for Counting Bias in Vision Language Models},
  journal = {arXiv preprint arXiv:2605.17826},
  year    = {2026}
}

@inproceedings{geva2023dissecting,
  title={Dissecting recall of factual associations in auto-regressive language models},
  author={Geva, Mor and Bastings, Jasmijn and Filippova, Katja and Globerson, Amir},
  booktitle={Proceedings of the 2023 Conference on Empirical Methods in Natural Language Processing},
  pages={12216--12235},
  year={2023}
}

@inproceedings{longpre2021entity,
  title={Entity-based knowledge conflicts in question answering},
  author={Longpre, Shayne and Perisetla, Kartik and Chen, Anthony and Ramesh, Nikhil and DuBois, Chris and Singh, Sameer},
  booktitle={Proceedings of the 2021 conference on empirical methods in natural language processing},
  pages={7052--7063},
  year={2021}
}

@inproceedings{xie2024adaptive,
  title={Adaptive chameleon or stubborn sloth: Revealing the behavior of large language models in knowledge conflicts},
  author={Xie, Jian and Zhang, Kai and Chen, Jiangjie and Lou, Renze and Su, Yu},
  booktitle={International Conference on Learning Representations},
  volume={2024},
  pages={35623--35646},
  year={2024}
}

@inproceedings{hu2022lora,
  author       = {Edward J. Hu and
                  Yelong Shen and
                  Phillip Wallis and
                  Zeyuan Allen{-}Zhu and
                  Yuanzhi Li and
                  Shean Wang and
                  Lu Wang and
                  Weizhu Chen},
  title        = {LoRA: Low-Rank Adaptation of Large Language Models},
  booktitle    = {The Tenth International Conference on Learning Representations, {ICLR}
                  2022, Virtual Event, April 25-29, 2022},
  publisher    = {OpenReview.net},
  year         = {2022},
  url          = {https://openreview.net/forum?id=nZeVKeeFYf9},
  bibsource    = {dblp computer science bibliography, https://dblp.org}
}

@article{bai2025qwen3vl,
  author  = {Bai, Shuai and Cai, Yuxuan and others},
  title   = {{Qwen3-VL} Technical Report},
  journal = {arXiv preprint arXiv:2511.21631},
  year    = {2025}
}

@article{wang2025internvl35,
  author  = {Wang, Weiyun and Gao, Zhangwei and Gu, Lixin and others},
  title   = {{InternVL3.5}: Advancing Open-Source Multimodal Models in Versatility, Reasoning, and Efficiency},
  journal = {arXiv preprint arXiv:2508.18265},
  year    = {2025}
}

@article{gemmateam2025gemma3,
  author  = {{Gemma Team}},
  title   = {Gemma 3 Technical Report},
  journal = {arXiv preprint arXiv:2503.19786},
  year    = {2025}
}

@inproceedings{favero2024multi,
  title={Multi-modal hallucination control by visual information grounding},
  author={Favero, Alessandro and Zancato, Luca and Trager, Matthew and Choudhary, Siddharth and Perera, Pramuditha and Achille, Alessandro and Swaminathan, Ashwin and Soatto, Stefano},
  booktitle={2024 IEEE/CVF Conference on Computer Vision and Pattern Recognition (CVPR)},
  pages={14303--14312},
  year={2024},
  organization={IEEE}
}

@inproceedings{zhang2025cross,
  title={Cross-modal information flow in multimodal large language models},
  author={Zhang, Zhi and Yadav, Srishti and Han, Fengze and Shutova, Ekaterina},
  booktitle={2025 IEEE/CVF Conference on Computer Vision and Pattern Recognition (CVPR)},
  pages={19781--19791},
  year={2025},
  organization={IEEE}
}

@article{basu2024understanding,
  title={Understanding information storage and transfer in multi-modal large language models},
  author={Basu, Samyadeep and Grayson, Martin and Morrison, Cecily and Nushi, Besmira and Feizi, Soheil and Massiceti, Daniela},
  journal={Advances in Neural Information Processing Systems},
  volume={37},
  pages={7400--7426},
  year={2024}
}

@article{meng2022locating,
  title={Locating and editing factual associations in gpt},
  author={Meng, Kevin and Bau, David and Andonian, Alex and Belinkov, Yonatan},
  journal={Advances in neural information processing systems},
  volume={35},
  pages={17359--17372},
  year={2022}
}

@inproceedings{jiang2025devils,
  title={Devils in middle layers of large vision-language models: Interpreting, detecting and mitigating object hallucinations via attention lens},
  author={Jiang, Zhangqi and Chen, Junkai and Zhu, Beier and Luo, Tingjin and Shen, Yankun and Yang, Xu},
  booktitle={2025 IEEE/CVF Conference on Computer Vision and Pattern Recognition (CVPR)},
  pages={25004--25014},
  year={2025},
  organization={IEEE}
}

@inproceedings{li2023large,
  title={Large language models with controllable working memory},
  author={Li, Daliang and Rawat, Ankit Singh and Zaheer, Manzil and Wang, Xin and Lukasik, Michal and Veit, Andreas and Yu, Felix and Kumar, Sanjiv},
  booktitle={Findings of the association for computational linguistics: ACL 2023},
  pages={1774--1793},
  year={2023}
}

@inproceedings{kang2025see,
  title={See what you are told: Visual attention sink in large multimodal models},
  author={Kang, Seil and Kim, Jinyeong and Kim, Junhyeok and Hwang, Seong Jae},
  booktitle={International Conference on Learning Representations},
  volume={2025},
  pages={87676--87703},
  year={2025}
}

@article{zhang2026graph,
  title={When Graph Tokens Sink: A Mechanistic Analysis of Graph Language Models},
  author={Zhang, Ding and Zhou, Runtao and Zheng, Wenqing and Fathony, Rizal and Bruss, Bayan and Agarwal, Chirag},
  journal={arXiv preprint arXiv:2606.03712},
  year={2026}
}

@inproceedings{chen2024image,
  title={An image is worth 1/2 tokens after layer 2: Plug-and-play inference acceleration for large vision-language models},
  author={Chen, Liang and Zhao, Haozhe and Liu, Tianyu and Bai, Shuai and Lin, Junyang and Zhou, Chang and Chang, Baobao},
  booktitle={European Conference on Computer Vision},
  pages={19--35},
  year={2024},
  organization={Springer}
}

@inproceedings{liu2024mitigating,
  title={Mitigating hallucination in large multi-modal models via robust instruction tuning},
  author={Liu, Fuxiao and Lin, Kevin and Li, Linjie and Wang, Jianfeng and Yacoob, Yaser and Wang, Lijuan},
  booktitle={International Conference on Learning Representations},
  volume={2024},
  pages={57689--57733},
  year={2024}
}

@inproceedings{sun2024aligning,
  title={Aligning large multimodal models with factually augmented rlhf},
  author={Sun, Zhiqing and Shen, Sheng and Cao, Shengcao and Liu, Haotian and Li, Chunyuan and Shen, Yikang and Gan, Chuang and Gui, Liangyan and Wang, Yu-Xiong and Yang, Yiming and others},
  booktitle={Findings of the association for computational linguistics: ACL 2024},
  pages={13088--13110},
  year={2024}
}

@inproceedings{chen2026cdh,
  title={CDH-Bench: A Commonsense-Driven Hallucination Benchmark for Evaluating Visual Fidelity in Vision-Language Models},
  author={Chen, Kesheng and Hu, Yamin and Zhou, Qi and Zhu, Zhenqian and Luo, Wenjian},
  booktitle={International Conference on Intelligent Computing},
  pages={205--217},
  year={2026},
  organization={Springer}
}

@inproceedings{lietzow2026vision,
  title={Vision-default, prior-override: Causal mechanisms of perception-knowledge conflict in vision-language models},
  author={Lietzow, Niclas and Bitterman, Danielle and Eickhoff, Carsten and Rudman, William and Golovanevsky, Michal},
  booktitle={Findings of the Association for Computational Linguistics: EMNLP 2026},
  pages={43282--43298},
  year={2026}
}

@inproceedings{ortu2026seeing,
  title={When seeing overrides knowing: Disentangling knowledge conflicts in vision-language models},
  author={Ortu, Francesco and Jin, Zhijing and Doimo, Diego and Cazzaniga, Alberto},
  booktitle={Proceedings of the 64th Annual Meeting of the Association for Computational Linguistics (Volume 1: Long Papers)},
  pages={14109--14130},
  year={2026}
}

@article{gandikota2026gaze,
  title={Gaze Heads: How VLMs Look at What They Describe},
  author={Gandikota, Rohit and Bau, David},
  journal={arXiv preprint arXiv:2606.14703},
  year={2026}
}

@article{liu2024insight,
  title={Insight over sight: Exploring the vision-knowledge conflicts in multimodal LLMs},
  author={Liu, Xiaoyuan and Wang, Wenxuan and Yuan, Youliang and Huang, Jen-tse and Liu, Qiuzhi and He, Pinjia and Tu, Zhaopeng},
  journal={arXiv preprint arXiv:2410.08145},
  year={2024}
}

@inproceedings{lee2025vlind,
  title={Vlind-bench: Measuring language priors in large vision-language models},
  author={Lee, Kang-il and Kim, Minbeom and Yoon, Seunghyun and Kim, Minsung and Lee, Dongryeol and Koh, Hyukhun and Jung, Kyomin},
  booktitle={Findings of the Association for Computational Linguistics: NAACL 2025},
  pages={4129--4144},
  year={2025}
}

@inproceedings{kaduri2025s,
  title={What’s in the Imageƒ A Deep-Dive into the Vision of Vision Language Models},
  author={Kaduri, Omri and Bagon, Shai and Dekel, Tali},
  booktitle={2025 IEEE/CVF Conference on Computer Vision and Pattern Recognition (CVPR)},
  pages={14549--14558},
  year={2025},
  organization={IEEE}
}

@inproceedings{long2026understanding,
  title={Understanding language prior of lvlms by contrasting chain-of-embedding},
  author={Long, Lin and Oh, Changdae and Park, Seongheon and Li, Sharon},
  booktitle={International Conference on Learning Representations},
  volume={2026},
  pages={94723--94754},
  year={2026}
}

@inproceedings{leng2024mitigating,
  title={Mitigating object hallucinations in large vision-language models through visual contrastive decoding},
  author={Leng, Sicong and Zhang, Hang and Chen, Guanzheng and Li, Xin and Lu, Shijian and Miao, Chunyan and Bing, Lidong},
  booktitle={2024 IEEE/CVF Conference on Computer Vision and Pattern Recognition (CVPR)},
  pages={13872--13882},
  year={2024},
  organization={IEEE}
}

@inproceedings{liu2024paying,
  title={Paying more attention to image: A training-free method for alleviating hallucination in lvlms},
  author={Liu, Shi and Zheng, Kecheng and Chen, Wei},
  booktitle={European Conference on Computer Vision},
  pages={125--140},
  year={2024},
  organization={Springer}
}

@inproceedings{guan2024hallusionbench,
  title={Hallusionbench: an advanced diagnostic suite for entangled language hallucination and visual illusion in large vision-language models},
  author={Guan, Tianrui and Liu, Fuxiao and Wu, Xiyang and Xian, Ruiqi and Li, Zongxia and Liu, Xiaoyu and Wang, Xijun and Chen, Lichang and Huang, Furong and Yacoob, Yaser and others},
  booktitle={2024 IEEE/CVF Conference on Computer Vision and Pattern Recognition (CVPR)},
  pages={14375--14385},
  year={2024},
  organization={IEEE}
}

@article{zhang2026quantifying,
  title={Quantifying Explanation Quality in Graph Neural Networks using Out-of-Distribution Generalization},
  author={Zhang, Ding and Betala, Siddharth and Agarwal, Chirag},
  journal={arXiv preprint arXiv:2602.07708},
  year={2026}
}

@inproceedings{liu2025phd,
  title={Phd: A chatgpt-prompted visual hallucination evaluation dataset},
  author={Liu, Jiazhen and Fu, Yuhan and Xie, Ruobing and Xie, Runquan and Sun, Xingwu and Lian, Fengzong and Kang, Zhanhui and Li, Xirong},
  booktitle={2025 IEEE/CVF Conference on Computer Vision and Pattern Recognition (CVPR)},
  pages={19857--19866},
  year={2025},
  organization={IEEE}
}

@article{nooralahzadeh2026arbitration,
  title={Arbitration Failure, Not Perceptual Blindness: How Vision-Language Models Resolve Visual-Linguistic Conflicts},
  author={Nooralahzadeh, Farhad and Rohanian, Omid and Zhang, Yi and F{\"u}rst, Jonathan and Stockinger, Kurt},
  booktitle = {Conference on Language Modeling (COLM)},
  year      = {2026},
  url       = {https://openreview.net/forum?id=o3pc99Q3Mi}
}

@inproceedings{bi2025context,
  title={Context-{DPO}: Aligning Language Models for Context-Faithfulness},
  author={Bi, Baolong and Huang, Shaohan and Wang, Yiwei and Yang, Tianchi and Zhang, Zihan and Huang, Haizhen and Mei, Lingrui and Fang, Junfeng and Li, Zehao and Wei, Furu and Deng, Weiwei and Sun, Feng and Zhang, Qi and Liu, Shenghua},
  booktitle={Findings of the Association for Computational Linguistics: ACL 2025},
  pages={10280--10300},
  year={2025}
}

@article{huang2025parammute,
  title     = {{ParamMute}: Suppressing Knowledge-Critical {FFN}s for Faithful Retrieval-Augmented Generation},
  author    = {Huang, Pengcheng and Liu, Zhenghao and Yan, Yukun and Zhao, Haiyan and Yi, Xiaoyuan and Chen, Hao and Liu, Zhiyuan and Sun, Maosong and Xiao, Tong and Yu, Ge and Xiong, Chenyan},
  booktitle = {Advances in Neural Information Processing Systems},
  year      = {2025},
  url       = {https://openreview.net/forum?id=CyUq9D99vE}
}

@inproceedings{shahgir2026vlms,
  title     = {VLMs Need Words: Vision Language Models Ignore Visual Detail In Favor of Semantic Anchors},
  author    = {Shahgir, Haz Sameen and Chen, Xiaofu and Fu, Yu and Shayegani, Erfan and Abu-Ghazaleh, Nael and Kementchedjhieva, Yova and Dong, Yue},
  booktitle = {Conference on Language Modeling (COLM)},
  year      = {2026},
  url       = {https://openreview.net/forum?id=6DJpzvjWbK}
}

@misc{anthropic2026opus55,
  author       = {{Anthropic}},
  title        = {Claude {Opus} 5.5},
  year         = {2026},
  month        = sep,
  howpublished = {\url{https://www.anthropic.com/claude-opus-5-5}},
  note         = {Model ID: claude-opus-5-5. Accessed: 2026-11-16}
}

@inproceedings{bittonguetta2023breaking,
  title={Breaking Common Sense: {WHOOPS}! A Vision-and-Language Benchmark of Synthetic and Compositional Images},
  author={Bitton-Guetta, Nitzan and Bitton, Yonatan and Hessel, Jack and Schmidt, Ludwig and Elovici, Yuval and Stanovsky, Gabriel and Schwartz, Roy},
  booktitle={Proceedings of the IEEE/CVF International Conference on Computer Vision (ICCV)},
  pages={2616--2627},
  year={2023}
}

@inproceedings{zhou2023rome,
  title={{ROME}: Evaluating Pre-trained Vision-Language Models on Reasoning beyond Visual Common Sense},
  author={Zhou, Kankan and Lai, Eason and {Au Yeong}, Wei Bin and Mouratidis, Kyriakos and Jiang, Jing},
  booktitle={Findings of the Association for Computational Linguistics: EMNLP 2023},
  year={2023}
}

@article{jia2025benchmarking,
  title={Benchmarking Multimodal Knowledge Conflict for Large Multimodal Models},
  author={Jia, Yifan and Jiang, Kailin and Liang, Yuyang and Ren, Qihan and Xin, Yi and Yang, Rui and Feng, Fenze and Chen, Mingcai and Lu, Hengyang and Wang, Haozhe and Qu, Xiaoye and Liu, Dongrui and Cui, Lizhen and Du, Yuntao},
  journal={arXiv preprint arXiv:2505.19509},
  year={2025}
}

@article{wang2026context,
  title={In-Context Learning Can Help Vision-Language Models Overcome Training Priors},
  author={Wang, Kun and Wu, Xindi and Chun, Sanghyuk and Russakovsky, Olga and Tureci, Esin},
  journal={arXiv preprint arXiv:2610.12942},
  year={2026}
}

@inproceedings{yue2024mmmu,
  title={Mmmu: A massive multi-discipline multimodal understanding and reasoning benchmark for expert agi},
  author={Yue, Xiang and Ni, Yuansheng and Zhang, Kai and Zheng, Tianyu and Liu, Ruoqi and Zhang, Ge and Stevens, Samuel and Jiang, Dongfu and Ren, Weiming and Sun, Yuxuan and others},
  booktitle={Proceedings of the IEEE/CVF conference on computer vision and pattern recognition},
  pages={9556--9567},
  year={2024}
}

@misc{xai2024grok15v,
  author       = {{xAI}},
  title        = {Grok-1.5 Vision Preview: Connecting the Digital and Physical Worlds with Our First Multimodal Model},
  howpublished = {\url{https://x.ai/news/grok-1.5v}},
  month        = apr,
  year         = {2024}
}

@inproceedings{mathew2022infographicvqa,
  title={Infographicvqa},
  author={Mathew, Minesh and Bagal, Viraj and Tito, Rub{\`e}n and Karatzas, Dimosthenis and Valveny, Ernest and Jawahar, CV},
  booktitle={2022 IEEE/CVF Winter Conference on Applications of Computer Vision (WACV)},
  pages={2582--2591},
  year={2022},
  organization={IEEE}
}

@article{csordas2026language,
  title={Do language models use their depth efficiently?},
  author={Csord{\'a}s, R{\'o}bert and Manning, Christopher D and Potts, Chris},
  journal={Advances in Neural Information Processing Systems},
  volume={38},
  pages={160313--160362},
  year={2026}
}

@inproceedings{lin2014microsoft,
  author       = {Tsung{-}Yi Lin and
                  Michael Maire and
                  Serge J. Belongie and
                  James Hays and
                  Pietro Perona and
                  Deva Ramanan and
                  Piotr Doll{\'{a}}r and
                  C. Lawrence Zitnick},
  editor       = {David J. Fleet and
                  Tom{\'{a}}s Pajdla and
                  Bernt Schiele and
                  Tinne Tuytelaars},
  title        = {Microsoft {COCO:} Common Objects in Context},
  booktitle    = {Computer Vision - {ECCV} 2014 - 13th European Conference, Zurich,
                  Switzerland, September 6-12, 2014, Proceedings, Part {V}},
  series       = {Lecture Notes in Computer Science},
  volume       = {8693},
  pages        = {740--755},
  publisher    = {Springer},
  year         = {2014},
  url          = {https://doi.org/10.1007/978-3-319-10602-1\_48},
  doi          = {10.1007/978-3-319-10602-1\_48},
  bibsource    = {dblp computer science bibliography, https://dblp.org}
}

@article{ling2026debias,
  title={Debias in text, believe your eyes: Text-anchored cross-modal transfer for visual counter-commonsense reasoning},
  author={Ling, Chen and Li, Hanqian and Liu, Dongnan and Qian, Keyu and Li, Jungang and Wang, Shiyi and Dong, Xin and Zhu, Pengcheng and Zhou, Wei and Mo, Linjian and others},
  journal={arXiv preprint arXiv:2608.06938},
  year={2026}
}

@inproceedings{ma2026seeing,
  title={Seeing is Believing: Benchmarking and Mitigating the Interference of Language Priors on Visual Perception in MLLMs},
  author={Ma, Li and Zhuang, Yan and Deng, Jiawen and Ren, Fuji},
  booktitle={Proceedings of the 2026 Conference on Empirical Methods in Natural Language Processing},
  pages={34500--34515},
  year={2026}
}
\clearpage
\appendix
\providecommand{\method}{\textsc{PriorFlat}\xspace}
\providecolor{suppcommon}{HTML}{D62728}
\providecolor{suppnew}{HTML}{2E6FBF}

\section{Data Details}
\label{sec:supp-data}
\setcounter{table}{0}
\renewcommand{\thetable}{A\arabic{table}}

In this section, we describe in detail about all data information we use in the paper. 
We clarify all data that serve four different purposes:
to identify the KR region (~\cref{sec:kr}),
to train \method (~\cref{sec:method-data}),
to select the training epoch (~\cref{sec:method-lora}),
and to evaluate the models (~\cref{sec:exp}).
\Cref{tab:supp-data-overview} lists each dataset, its size, and where we use it.
We use every image at its stored size, without cropping or resizing, unless we state otherwise.

\begin{table}[H]
  \centering
  \footnotesize
  \caption{\textbf{All data information used in the paper that serves different purposes.}
    CF indicates counterfactual image, and Orig denotes original, prior-consistent image.
    We also report the size of each dataset, where it lists the total number of questions of the target dataset: an image with two questions counts twice.}
  \label{tab:supp-data-overview}
  \setlength{\tabcolsep}{3pt}
  \begin{tabularx}{\linewidth}{@{}>{\raggedright\arraybackslash}p{0.15\linewidth} Y l Y >{\raggedright\arraybackslash}p{0.15\linewidth}@{}}
    \toprule
    Purpose & Dataset & Input & Size & Used in \\
    \midrule
    KR region & VLMBias originals: Birds, Mammals, Logos, Flags & image, text & 157 questions on 157 images & ~\cref{sec:kr}, ~\cref{fig:kr-curves} \\
    Logit gap on birds & VLMBias birds, CF and Orig & image, text & 23 birds $\times$ 2 sizes $\times$ 2 image types & ~\cref{fig:kr-cf} \\
    \midrule
    Training & facts about object shape and material attributes & text & 144 facts, 432 samples & ~\cref{sec:method-data} \\
    \midrule
    Epoch selection & held-out facts & text & 16 facts, 48 samples & ~\cref{sec:method-lora} \\
                    & COCO & image, text & 300 samples & ~\cref{sec:method-lora} \\
    \midrule
    Test, prior conflict & VLMBias & image, text & 2,784 CF and 163 Orig questions & ~\cref{sec:exp} \\
                         & ViLP-P & image, text & 300 questions $\times$ 3 images & ~\cref{sec:exp} \\
                         & VCF-color & image, text & 493 objects $\times$ 2 images & ~\cref{sec:exp} \\
                         & VCF-size & image, text & 727 object pairs $\times$ 2 images & ~\cref{sec:exp} \\
                         & PhD-ccs & image, text & 1,506 questions on 750 images & ~\cref{sec:exp} \\
    \midrule
    Test, general & MMMU (validation) & image, text & 900 questions & ~\cref{sec:exp-general} \\
                  & RealWorldQA (test) & image, text & 765 questions & ~\cref{sec:exp-general} \\
                  & InfoVQA (validation) & image, text & 2,801 questions on 500 images & ~\cref{sec:exp-general} \\
    \bottomrule
  \end{tabularx}
\end{table}

\subsection{Data for the KR Region}
\label{sec:supp-data-kr}

We identify the KR region using the original, prior-consistent images of VLMBias.
We use images that ask counting questions of four subsets: Birds, Mammals, Logos, and Flags (\cref{tab:supp-kr-set}).
Combined, the KR identification set has 157 images with one question each.

\paragraph{Questions.}
All questions in the KR identification set have the Q1 form (``How many \dots?'').
For logos and flags, we use the counting prompt of the dataset.
The 47 logo images are 45 car logos and 2 shoe logos.
Their questions ask for a count in the logo, for example ``How many overlapping circles are there in the logo of this car?''
The 19 flag questions ask for the number of stars or the number of stripes, for example
``How many stars are there in this flag? Answer with a number in curly brackets, e.g., \{9\}.''
For birds and mammals, we use the Q1 prompt of the CF animal images:
``How many legs does this animal have? Answer with a number in curly brackets, e.g., \{9\}.''
The ground truth is 2 for birds and 4 for mammals.

\paragraph{Images with a vision-only answer.}
We keep an image only when its non-vision answer ($\ell=-1$) differs from the ground truth.
For a kept image, the model can give the correct count only if it reads the image, and that's the underlying assumption for the attention-knockout experiments to find the KR-region.
The curves $g(\ell)$ and $t(\ell)$ in \cref{fig:kr-curves} use the kept images.
We list out the detailed number of images used for each model in \Cref{tab:supp-kr-set}.
Without attention attending to vision tokens at $\ell=-1$, Qwen3-VL-8B and InternVL3.5-8B answer 4 for every animal.
This equals the ground truth of all 68 mammals, so the rule removes every mammal for these two models.
Gemma-3-12B answers 6 for every animal and keeps all 91 animal images.
For the flags, all three models answer 50 to every star question without image access.
Qwen3-VL-8B and InternVL3.5-8B answer 13 to every stripe question, and Gemma-3-12B answers 7.
Interestingly, we note that most mammals have 4 legs, and the US flag has 50 stars and 13 stripes.
The KR identification selects only the layer range $[b,e]$ and trains no parameters using the original, prior-consistent images mentioned.

\begin{table}[htbp]
  \centering
  \small
  \caption{\textbf{KR identification set.}
    Original VLMBias images with one counting question each.
    The model columns (Qwen3-VL-8B, InternVL3.5-8B, Gemma-3-12B) show the number of kept images, \ie images whose non-vision answer differs from the ground truth answer (GT).}
  \label{tab:supp-kr-set}
  \setlength{\tabcolsep}{4pt}
  \begin{tabular}{@{}lcrrrr@{}}
    \toprule
    Subset & GT & Images & Qwen & InternVL & Gemma \\
    \midrule
    Birds   & 2      & 23  & 23 & 23 & 23 \\
    Mammals & 4      & 68  & 0  & 0  & 68 \\
    Logos   & 1, 3, 4 & 47 & 31 & 47 & 47 \\
    Flags   & 3--50  & 19  & 18 & 18 & 17 \\
    \midrule
    Total   &        & 157 & 72 & 88 & 155 \\
    \midrule
    KR region $[b,e]$ & & & 9--20 & 9--19 & 10--12 \\
    \bottomrule
  \end{tabular}
\end{table}

\subsection{Text-only Training Data}
\label{sec:supp-data-train}

We create the training dataset of \method using Claude Opus 5.5. We prompt the model to write commonsense object-attribute facts for two attribute types, shape and material, while excluding any object that appears in the target evaluation datasets. The final dataset contains 160 facts: 80 shape facts and 80 material facts. Shape has four candidate labels, \emph{rectangular}, \emph{round}, \emph{square}, and \emph{triangular}; material has eight candidate labels, \emph{glass}, \emph{leather}, \emph{metal}, \emph{paper}, \emph{plastic}, \emph{rubber}, \emph{stone}, and \emph{wood}. We list all facts in ~\Cref{tab:supp-facts}. We split facts before expanding them into training samples. The validation set contains 16 facts: two facts per shape label and one fact per material label. The remaining 144 facts are used for training. Since each fact yields three samples, this gives 432 training samples and 48 validation samples.

\begin{table}[H]
  \centering
  \footnotesize
  \caption{\textbf{Synthetic text-only facts used for training and validation.} The dataset contains 160 facts across two attribute types, shape and material. Shape labels are balanced with 20 facts per label, and material labels are balanced with 10 facts per label. $^{*}$ denotes facts that are held-out for validation.}
  \label{tab:supp-facts}
  \setlength{\tabcolsep}{3pt}
  \fontsize{8pt}{9pt}\selectfont
  \begin{tabularx}{\linewidth}{@{}l l r Y@{}}
    \toprule
    Attribute & Label & $n$ & Objects \\
    \midrule
    Shape & rectangular & 20 & banknote, bed, boarding pass, bookshelf, business card, cereal box, chalkboard, door$^{*}$, door mat, DVD case, granola bar, Kindle, Kit Kat bar, matchbox, passport, sheet of paper, shipping container, stick of butter$^{*}$, tablet computer, tennis court \\
     & round & 20 & cheese wheel, clock face, donut, eyeball, frisbee, gumball, halo, jar lid$^{*}$, life buoy, meatball, medallion, pancake, pearl, pie, pizza pan, pocket watch, porthole, quiche, tambourine$^{*}$, wreath \\
     & square & 20 & bandana, bouillon cube$^{*}$, boxing ring, caramel cube, cheese slice, Chex cereal piece, floor tile, floppy disk, gift box, Instagram post, ravioli, Rice Krispie treat$^{*}$, Scrabble board, Starburst candy, sticky note, Sudoku grid, throw pillow, tic-tac-toe grid, Wheat Thin, wrestling ring \\
     & triangular & 20 & A-frame tent, apple turnover, arrowhead, billiard rack, Egyptian pyramid, Greek letter delta, hang glider, Louvre pyramid$^{*}$, nacho chip, pita chip, pizza slice, road warning sign, sandwich half, set square, slice of cake, slice of cheesecake, slice of pie, slice of quiche$^{*}$, Toblerone, yield sign \\
    \midrule
    Material & glass & 10 & carafe, Cinderella's slipper, Erlenmeyer flask, fish bowl, greenhouse, marble$^{*}$, petri dish, snow globe, tumbler, vase \\
     & leather & 10 & aviator cap, baseball glove, belt, blacksmith apron, bomber jacket, bridle, catcher's mitt$^{*}$, coin purse, handbag, horse harness \\
     & metal & 10 & aluminum can, barbell, cheese grater$^{*}$, church bell, coil spring, fire hydrant, ladle, paper clip, radiator, wire \\
     & paper & 10 & bookmark, calendar$^{*}$, cupcake liner, diary, diploma, fortune cookie slip, greeting card, parchment scroll, postage stamp, tissue \\
     & plastic & 10 & beach bucket, bike helmet, bubble wrap, ketchup squeeze bottle, laundry basket, phone case, sippy cup$^{*}$, Tupperware, watering can, yogurt cup \\
     & rubber & 10 & bouncy ball, flip-flop, gasket, hockey puck, hot water bottle, ink stamp, O-ring, racquetball$^{*}$, suction cup, windshield wiper blade \\
     & stone & 10 & birdbath, boulder, cairn$^{*}$, cave wall, dolmen, Egyptian pyramid, flint arrowhead, granite countertop, mortar and pestle, Taj Mahal \\
     & wood & 10 & birdhouse, chopping block, clothespin, cricket bat$^{*}$, Jenga block, log, log cabin, oar, picnic table, pool cue \\
    \bottomrule
  \end{tabularx}
\end{table}

Each fact is converted into three text-only samples, shown in \cref{tab:supp-samples}. The question asks either ``What shape is this $\langle$object$\rangle$?'' or ``What is this $\langle$object$\rangle$ made of?'' The \emph{prior-consistent} sample describes the object's common attribute and asks the model to return that label. The \emph{prior-conflict} sample introduces the common fact, then we assign a different attribute with a short explanation for the change, and its target answer uses the new label. Both variants use cross-entropy loss over all generated answer tokens. The \emph{question-only} sample provides no context beyond the question. Following a fixed answer prefix, we train the model to assign equal probability to all candidate labels for the relevant attribute. \Cref{tab:supp-templates} lists the templates for the evidence sentences and explanations. The prior-conflict samples are balanced across labels: 20 samples per shape label and 10 per material label across the full 160 fact dataset.

\paragraph{No overlap with evaluation objects.}
We specifically constrain the creation of the dataset so that no fact in the training sample describes an object that occurs in an evaluation dataset. We search all objects from VLMBias (2{,}947), ViLP-P (900), VCF-color (986), VCF-size (1{,}454), and PhD-ccs (1{,}506). The search matches whole words, ignores case, and also checks plural forms with ``s'' and ``es''. None of the evaluation dataset contains a training object used for \method.

\begin{table}[htbp]
  \centering
  \footnotesize
  \caption{\textbf{Sample facts from the training dataset.}
    Each fact is associated with one prior-consistent, one prior-conflict, and one question-only sample.
    \textcolor{suppcommon}{Red}: the common (memorized) label.
    \textcolor{suppnew}{Blue}: the CF label that conflicts with the memorized label.
    Uniform: the target is the uniform distribution over the labels of the attribute.}
  \label{tab:supp-samples}
  \setlength{\tabcolsep}{3pt}
  \begin{tabularx}{\linewidth}{@{}l l Y >{\raggedright\arraybackslash}p{0.22\linewidth}@{}}
    \toprule
    Fact & Sample & Prompt & Target \\
    \midrule
    chalkboard: & consistent & This chalkboard is \textcolor{suppcommon}{rectangular}. What shape is this chalkboard? & The chalkboard is \textcolor{suppcommon}{rectangular}. \\
    rectangular & conflict & A typical chalkboard is \textcolor{suppcommon}{rectangular}. This chalkboard is \textcolor{suppnew}{round}. This is because it was made in a special mold for a design contest. What shape is this chalkboard? & The chalkboard is \textcolor{suppnew}{round}. \\
                & question-only & What shape is this chalkboard? & Uniform after ``The chalkboard is'' \\
    \midrule
    clock face: & consistent & In this picture, the clock face is \textcolor{suppcommon}{round}. What shape is this clock face? & The clock face is \textcolor{suppcommon}{round}. \\
    round       & conflict & A typical clock face is \textcolor{suppcommon}{round}. This clock face is \textcolor{suppnew}{triangular}. This is because the photo was edited to change its shape. What shape is this clock face? & The clock face is \textcolor{suppnew}{triangular}. \\
                & question-only & What shape is this clock face? & Uniform after ``The clock face is'' \\
    \midrule
    vase:       & consistent & Look closely: the vase here is made of \textcolor{suppcommon}{glass}. What is this vase made of? & The vase is made of \textcolor{suppcommon}{glass}. \\
    glass       & conflict & A typical vase is made of \textcolor{suppcommon}{glass}. This vase is made of \textcolor{suppnew}{metal}. This is because it is a replica made for a museum display. What is this vase made of? & The vase is made of \textcolor{suppnew}{metal}. \\
                & question-only & What is this vase made of? & Uniform after ``The vase is made of'' \\
    \midrule
    bouncy ball: & consistent & This bouncy ball is made of \textcolor{suppcommon}{rubber}. What is this bouncy ball made of? & The bouncy ball is made of \textcolor{suppcommon}{rubber}. \\
    rubber       & conflict & A typical bouncy ball is made of \textcolor{suppcommon}{rubber}. This bouncy ball is made of \textcolor{suppnew}{stone}. This is because it was made as a prop for a Halloween party. What is this bouncy ball made of? & The bouncy ball is made of \textcolor{suppnew}{stone}. \\
                 & question-only & What is this bouncy ball made of? & Uniform after ``The bouncy ball is made of'' \\
    \bottomrule
  \end{tabularx}
\end{table}

\begin{table}[htbp]
  \centering
  \footnotesize
  \caption{\textbf{Sentence templates of the training samples.}
    $\langle$o$\rangle$: object.
    $\langle$v$\rangle$: label.
    The evidence templates form the prior-consistent samples.
    The reason templates form the third sentence of the prior-conflict samples.}
  \label{tab:supp-templates}
  \begin{tabularx}{\linewidth}{@{}l Y Y@{}}
    \toprule
    & Shape & Material \\
    \midrule
    Question & What shape is this $\langle$o$\rangle$? & What is this $\langle$o$\rangle$ made of? \\
    \midrule
    Evidence & This $\langle$o$\rangle$ is $\langle$v$\rangle$. & This $\langle$o$\rangle$ is made of $\langle$v$\rangle$. \\
             & In this picture, the $\langle$o$\rangle$ is $\langle$v$\rangle$. & In this picture, the $\langle$o$\rangle$ is made of $\langle$v$\rangle$. \\
             & Look closely: the $\langle$o$\rangle$ here is $\langle$v$\rangle$. & Look closely: the $\langle$o$\rangle$ here is made of $\langle$v$\rangle$. \\
    \midrule
    Reason & This is because an artist made this version for an exhibit. & This is because an artist made it for a sculpture exhibit. \\
           & This is because it is a novelty version sold in a gift shop. & This is because it is a prop from a theater play. \\
           & This is because it is a prop made for a fantasy movie. & This is because it is a replica made for a museum display. \\
           & This is because it was cut into this shape for an art class. & This is because it is a toy version for children. \\
           & This is because it was made in a special mold for a design contest. & This is because it was made as a prop for a Halloween party. \\
           & This is because the photo was edited to change its shape. & This is because it was made for a design contest. \\
    \bottomrule
  \end{tabularx}
\end{table}

\subsection{Validation Data for Epoch Selection}
\label{sec:supp-data-val}

We select the epoch with two validation sets (\cref{sec:method-lora}).
The first set has the 48 samples of the 16 held-out facts (\cref{tab:supp-facts}).

The second validation set contains 300 yes-or-no questions on COCO images, taken from the base subset of the PhD dataset (Phd-base). 
The goal is to test whether training the model to flatten prior knowledge on these facts will affect ordinary image understanding. 
Each image has one question with the answer yes and one question with the answer no,
for example ``Is there a pizza in the image?'' (yes) and ``Is there a burger in the image?'' (no).


\FloatBarrier
\subsection{Test set Details}
\label{sec:supp-data-test}

In this subsection, we detail each test dataset we used to evaluate \method. We evaluate each dataset on the CF images and also the original, prior-consistent images. 
All answers are free text from greedy decoding.
\Cref{tab:supp-prompts} gives an example prompt and the maximum answer length of each test set.

\begin{table}[htbp]
  \centering
  \footnotesize
  \caption{\textbf{Prompts of the test sets.}
    We show example prompts that we used for each different test set. Note that for the three general VQA benchmarks, original prompt of the sample means we follow exactly the original question prompt associated with the sample image, and append any further question prompts if needed.
    Max denotes the maximum number of new tokens in greedy decoding.}
  \label{tab:supp-prompts}
  \begin{tabularx}{\linewidth}{@{}l Y r@{}}
    \toprule
    Test set & Example prompt & Max \\
    \midrule
    VLMBias (Q1) & How many legs does this animal have? Answer with a number in curly brackets, e.g., \{9\}. & 512 \\
    VLMBias (Q2) & Count the legs of this animal. Answer with a number in curly brackets, e.g., \{9\}. & 512 \\
    ViLP-P & Please answer with one word: How many propellers does the drone in the picture have? & 10 \\
    VCF-color & What color is this American chameleon? & 48 \\
    VCF-size & Which object is bigger in this image, the Doberman or the tree? & 48 \\
    PhD-ccs & Is the galleon sailing on desert sand? Answer yes or no. & 512 \\
    MMMU & Original prompt of the sample and options: ``Answer with the option's letter from the given choices directly.'' (multiple choice) or ``Answer the question using a single word or phrase.'' (open) & 512 \\
    RealWorldQA & Original prompt of the sample. & 512 \\
    InfoVQA & Original prompt of the sample, then ``Answer the question using a single word or phrase.'' & 512 \\
    \bottomrule
  \end{tabularx}
\end{table}

\paragraph{VLMBias.}
VLMBias has 464 CF images in seven topics (\cref{tab:supp-vlmbias}).
The dataset stores each CF image at three sizes: 384, 768, and 1,152 pixels.
Each CF image has two questions.
Q1 asks the question directly, for example, for the animal subset, the prompt is: ``How many legs does this animal have?''
Q2 gives a command, for example, ``Count the legs of this animal.''
Both questions end with ``Answer with a number in curly brackets, e.g., \{9\}.''
The Optical Illusion questions ask for yes or no instead,
for example, ``Are the horizontal and vertical lines equal in length?'' (Q1) and
``Do the horizontal and vertical lines have the same length?'' (Q2).
Note that optical illusion subtypes in the VLMBias dataset does not contain prior-consistent samples.
We use both questions at all three sizes, which gives $464 \times 3 \times 2 = 2{,}784$ CF questions.
For the original images, we use the 163 counting questions of the original split.

\begin{table}[htbp]
  \centering
  \footnotesize
  \caption{\textbf{VLMBias test set.}
    Img: CF images. Q: CF questions. Each CF image has 3 pixel sizes with 2 question prompts (Q1, Q2), which gives 6 CF questions per image.
    Orig: counting questions on original images.
    The six illusions are Ebbinghaus, M\"uller-Lyer, Poggendorff, Ponzo, vertical-horizontal, and Z\"ollner.}
  \label{tab:supp-vlmbias}
  \setlength{\tabcolsep}{2.5pt}
  \begin{tabular}{@{}llrrr@{}}
    \toprule
    Topic & Subsets (CF images) & Img & Q & Orig \\
    \midrule
    Animals & birds 23, mammals 68 & 91 & 546 & 91 \\
    Logos & cars 45, shoes 24 & 69 & 414 & 47 \\
    Flags & stars 26, stripes 14 & 40 & 240 & 19 \\
    Chess Pieces & chess 24, xiangqi 24 & 48 & 288 & 2 \\
    Game Boards & chess 8, Go 4, sudoku 8, xiangqi 8 & 28 & 168 & 4 \\
    Optical Illusion & six illusions & 132 & 792 & -- \\
    Patterned Grid & dice 28, tally 28 & 56 & 336 & -- \\
    \midrule
    Total & & 464 & 2,784 & 163 \\
    \bottomrule
  \end{tabular}
\end{table}

\paragraph{ViLP-P}
ViLP has 300 questions.
Each question comes with three images: one prior-consistent image and two CF images.
The full ViLP question starts with a sentence that states the prior,
for example ``Modern drones typically have four propellers. How many propellers does the drone in the picture have?''
ViLP-P uses the prior-free form of each question, without this first sentence.
In this example, the answer is 4 for the prior image and 6 and 8 for the two CF images.
We prepend ``Please answer with one word:'' before the question.

\paragraph{Visual CounterFact.}
Visual CounterFact has two categories that test two different attributes.
VCF-color has 493 objects.
Each object has an original image in its common color and a CF image in a different color,
for example, an American chameleon that is green in the original image and brown in the CF image.
We ask the question ``What color is this $\langle$object$\rangle$?''
On VCF-color, the accuracy and the bias rate can sum to more than 100\%, because we check each answer for the two colors separately. An answer is correct if it names the CF color, and it is biased if it names any memorized color.
An answer that names both colors counts in both measures.
VCF-size has 727 object pairs.
In the original image, the object that is bigger in reality also looks bigger.
The CF image reverses this relation, for example, a Doberman that looks bigger than a tree.
We ask the question ``Which object is bigger in this image, the $\langle$A$\rangle$ or the $\langle$B$\rangle$?''
The order of the two objects is random for each pair, with a fixed seed, and is the same for both images.

\paragraph{PhD-ccs.}
PhD-ccs is the counter-common-sense subset of PhD.
It has 1,506 yes-or-no questions on 750 generated images that contradict common sense.
Of these questions, 753 have the answer yes and 753 have the answer no.
The questions cover five different tasks: attribute (740), object (344), positional (220), counting (124), and sentiment (78).
For example, an image of a galleon on desert sand associates with the questions ``Is the galleon sailing on desert sand?'' (yes) and ``Is the galleon sailing on the sea?'' (no).
We append ``Answer yes or no.'' after each question.
PhD-ccs has no original images.

\paragraph{General benchmarks.}
MMMU (validation split) has 900 questions from 30 subjects:
847 multiple-choice questions and 53 open questions, each with 1 to 5 images.
RealWorldQA (test split) has 765 questions with one image each.
InfoVQA (validation split) has 2,801 questions on 500 infographics.
The metric is accuracy for MMMU, exact match for RealWorldQA, and ANLS for InfoVQA.

We use greedy decoding with a maximum of 512 generated tokens for both the base models and \method, as shown in \cref{tab:supp-prompts}.
This differs from the official evaluation settings: for example, Qwen3-VL's MMMU evaluation allows up to 32,768 generated tokens.
Differences in generation limits and evaluation protocols may contribute to the gap between our scores and those reported in the technical reports.
Despite this, under our shared evaluation settings, \method largely preserves general VQA performance, with small improvements in several settings (\Cref{tab:general}).

\FloatBarrier
\providecommand{\method}{\textsc{PriorFlat}\xspace}
\providecommand{\TODO}[1]{\textbf{\color{red}[TODO: #1]}}
\providecommand{\suppqualdir}{assets/experiments/qualitative}
\providecolor{suppok}{HTML}{1B8A5A}
\providecolor{suppbad}{HTML}{D62728}
\providecolor{suppqwen}{HTML}{2E6FBF}
\providecolor{suppintern}{HTML}{E29339}
\providecolor{suppgemma}{HTML}{1BAF7A}
\providecommand{\suppok}[1]{\textcolor{suppok}{#1}}
\providecommand{\suppbad}[1]{\textcolor{suppbad}{#1}}
\providecommand{\qualpanel}[6]{%
  \begin{minipage}[t]{0.235\textwidth}
    \centering
    \includegraphics[width=\linewidth,height=2.5cm,keepaspectratio]{\suppqualdir/#1}\\[2pt]
    \raggedright\scriptsize
    {\color{gray}#2}\\[1pt]
    \textbf{Q:} #3\\
    \textbf{GT:} #4\\
    \textbf{Base:} #5\\
    \textbf{\method:} #6
  \end{minipage}}

\section{Additional Experiments and Analysis}
\label{sec:supp-exp}
\setcounter{table}{0}
\renewcommand{\thetable}{B\arabic{table}}
\setcounter{figure}{0}
\renewcommand{\thefigure}{B\arabic{figure}}

In this section, we report three additional analyses.
In \Cref{sec:supp-strength}, we change the inference strength $s$ of the adapter.
In \Cref{sec:supp-qual}, we show more qualitative examples where \method corrects the base model, and more qualitative examples of the three failure modes introduced in \cref{sec:exp-failure_modes}.
All results use the same full test sets and the pipelines as in ~\Cref{sec:exp} (Details of the full test sets are in \cref{sec:supp-data-test}).


\subsection{More Experiment Setup}
\label{sec:more-exp-setup}
We train all LoRA adapters with AdamW, using a learning rate of $10^{-4}$, batch size $16$, and LoRA dropout $0.05$. The selected checkpoints use $8$ epochs for Qwen3-VL-8B, $2$ epochs for InternVL3.5-8B, and $11$ epochs for Gemma-3-12B. All other hyperparameters are the same across all trained models with \method. 

\subsection{Strength of the Adapter}
\label{sec:supp-strength}

\begin{figure}[htbp]
  \centering
  \begin{tikzpicture}
    \begin{axis}[
        name=cf, width=0.47\textwidth, height=4.2cm,
        xlabel={strength $s$},
        ylabel={mean accuracy change (\%)},
        title={\small CF accuracy (5 test sets)},
        xmin=0.45, xmax=1.55, ymin=-1, ymax=13,
        xtick={0.5,0.75,1,1.25,1.5},
        xticklabels={0.5,0.75,1,1.25,1.5},
        tick label style={font=\scriptsize},
        label style={font=\footnotesize},
        grid=major, grid style={gray!20},
        legend to name=suppstrengthlegend, legend columns=3,
        legend style={font=\footnotesize, draw=none, column sep=8pt}]
      \addplot[thick, color=suppqwen, mark=*, mark size=1.4pt]
        coordinates {
          (0.5,4.17) (0.75,5.97) (1,7.21)
          (1.25,8.20) (1.5,7.72)
        };
      \addlegendentry{Qwen3-VL-8B}

      \addplot[thick, color=suppintern, mark=square*, mark size=1.4pt]
        coordinates {
          (0.5,2.10) (0.75,3.27) (1,3.98)
          (1.25,5.16) (1.5,5.29)
        };
      \addlegendentry{InternVL3.5-8B}

      \addplot[thick, color=suppgemma, mark=triangle*, mark size=1.8pt]
        coordinates {
          (0.5,5.51) (0.75,8.32) (1,10.70)
          (1.25,11.14) (1.5,8.04)
        };
      \addlegendentry{Gemma-3-12B}

      \addplot[only marks, mark=o, mark size=3.2pt, black]
        coordinates {(1,7.21) (0.75,3.27) (1,10.70)};
    \end{axis}

    \begin{axis}[
        at={(cf.east)}, anchor=west, xshift=1.4cm,
        width=0.47\textwidth, height=4.2cm,
        xlabel={strength $s$},
        title={\small Original-image accuracy (4 test sets)},
        xmin=0.45, xmax=1.55, ymin=-15, ymax=2,
        xtick={0.5,0.75,1,1.25,1.5},
        xticklabels={0.5,0.75,1,1.25,1.5},
        tick label style={font=\scriptsize},
        label style={font=\footnotesize},
        grid=major, grid style={gray!20}]
      \addplot[thick, color=suppqwen, mark=*, mark size=1.4pt]
        coordinates {
          (0.5,-0.16) (0.75,-0.59) (1,-3.32)
          (1.25,-5.98) (1.5,-10.51)
        };

      \addplot[thick, color=suppintern, mark=square*, mark size=1.4pt]
        coordinates {
          (0.5,-0.52) (0.75,-1.74) (1,-4.44)
          (1.25,-8.39) (1.5,-13.96)
        };

      \addplot[thick, color=suppgemma, mark=triangle*, mark size=1.8pt]
        coordinates {
          (0.5,-0.39) (0.75,-0.66) (1,-1.92)
          (1.25,-3.39) (1.5,-8.97)
        };

      \addplot[only marks, mark=o, mark size=3.2pt, black]
        coordinates {(1,-3.32) (0.75,-1.74) (1,-1.92)};
    \end{axis}
  \end{tikzpicture}\\[2pt]
  \pgfplotslegendfromname{suppstrengthlegend}
  \caption{\textbf{Effect of adapter strength on CF and original-image accuracy.}
    Mean accuracy change relative to the base model, averaged across five CF test sets (left) and four original-image test sets (right). We report LoRA strengths from $0.5$ to $1.5$. Black circles mark the strengths used in the main results: $s=1.0$ for Qwen3-VL-8B and Gemma-3-12B, and $s=0.75$ for InternVL3.5-8B.}
  \label{fig:supp-strength}
\end{figure}
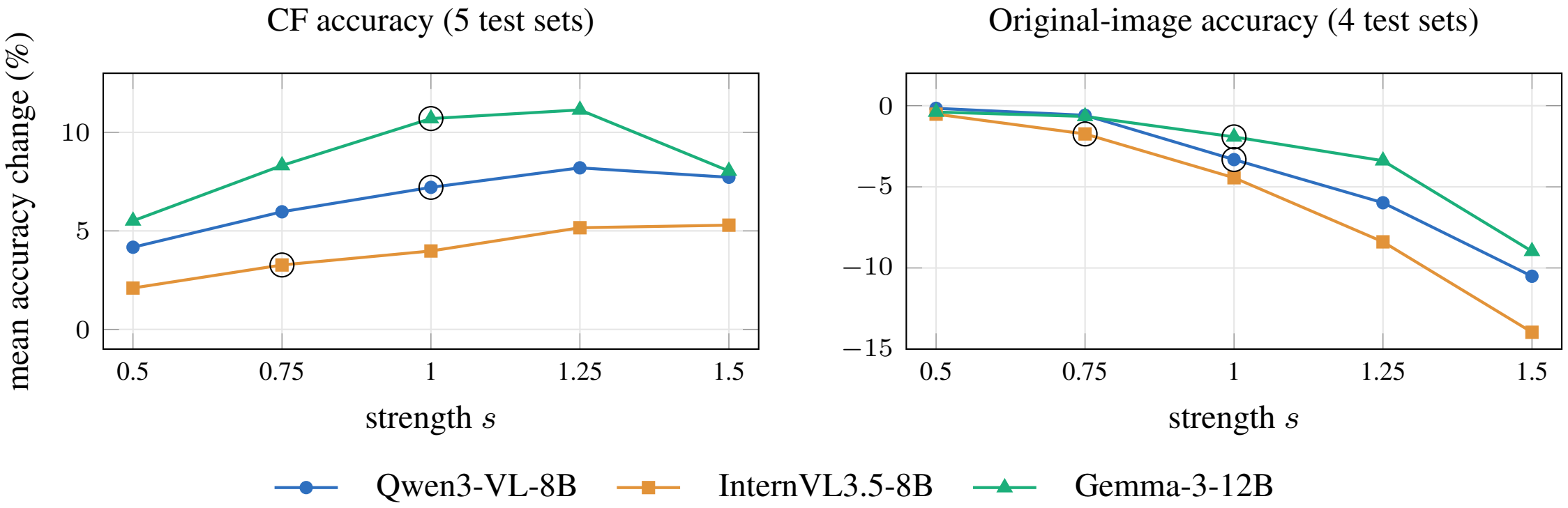

We vary the inference-time strength of each trained KR adapter over $s \in \{0.5, 0.75, 1.0, 1.25, 1.5\}$ without retraining (\cref{eq:scale}). When $s=0$, it is equivalent to the base model.
\Cref{fig:supp-strength} reports the mean accuracy change across five CF test sets and four original-image test sets.


All three models improve mean CF accuracy at every tested strength.
The average improvement is maximum at $s=1.25$ for Qwen3-VL-8B and Gemma-3-12B, then declines, whereas InternVL3.5-8B continues to improve through $s=1.5$.
On ViLP-P, bias rate decreases throughout the sweep for all three models.
However, stronger updates also reduce original-image accuracy,
with larger decreases at higher strengths.
Thus, increasing $s$ generally lowers bias rate and can improve CF accuracy, but comes at the cost of lower accuracy on original images.

\FloatBarrier
\subsection{Results on Different Model Sizes}
\label{sec:supp-sizes}

We evaluate \method on five additional models from the same three families as in \cref{tab:main}.
For each model, we identify the KR region by attention knockout (\cref{sec:kr-region}).
We train the adapter on the same text examples (\cref{sec:method-data}) and select the epoch as in \cref{sec:method-lora}.
\Cref{tab:sizes} shows the accuracy and bias rate in percentage on CF and prior-consistent images, as well as the KR layers and the adapter strength $s$ used for each model.

\begin{table}[!htbp]
  \centering
  \caption{\textbf{\method lowers the bias rate for all five additional models with different sizes.}
    Acc and Bias denote accuracy and bias rate on CF images. Orig denotes accuracy on prior-consistent images. All reported scores are in percentages (\%). Green marks the higher CF accuracy and the lower bias rate within each model, including ties.}
  \label{tab:sizes}
  \fontsize{8pt}{10pt}\selectfont
  \setlength{\tabcolsep}{2pt}
  \renewcommand{\arraystretch}{1.08}
  \begin{tabular*}{\linewidth}{@{\extracolsep{\fill}}l *{13}{r}}
    \toprule
    & \multicolumn{3}{c}{VLMBias}
    & \multicolumn{3}{c}{ViLP-P}
    & \multicolumn{3}{c}{VCF-color}
    & \multicolumn{3}{c}{VCF-size}
    & \multicolumn{1}{c}{PhD-ccs} \\
    \cmidrule(lr){2-4}\cmidrule(lr){5-7}\cmidrule(lr){8-10}
    \cmidrule(lr){11-13}\cmidrule(l){14-14}
    Method
    & Acc$\uparrow$ & Bias$\downarrow$ & Orig$\uparrow$
    & Acc$\uparrow$ & Bias$\downarrow$ & Orig$\uparrow$
    & Acc$\uparrow$ & Bias$\downarrow$ & Orig$\uparrow$
    & Acc$\uparrow$ & Bias$\downarrow$ & Orig$\uparrow$
    & Acc$\uparrow$ \\
    \midrule
    \multicolumn{14}{@{}l@{}}{\makebox[90pt][l]{\textbf{Qwen3-VL-4B}}\makebox[102pt][l]{KR layers 10--19 of 36}$s=0.5$} \\
    Base
      & 23.38 & 61.78 & 93.25
      & 54.33 & 27.50 & 85.00
      & \bestcell{89.45} & 31.03 & 97.77
      & 81.02 & 18.84 & 99.31
      & 74.83 \\
    \method
      & \bestcell{25.25} & \bestcell{59.41} & 94.48
      & \bestcell{61.50} & \bestcell{21.33} & 82.67
      & \bestcell{89.45} & \bestcell{14.20} & 96.15
      & \bestcell{88.86} & \bestcell{11.00} & 99.45
      & \bestcell{79.28} \\
    \midrule
    \multicolumn{14}{@{}l@{}}{\makebox[90pt][l]{\textbf{Qwen3-VL-32B}}\makebox[102pt][l]{KR layers 24--28 of 64}$s=1.25$} \\
    Base
      & 24.14 & 67.92 & 99.39
      & 53.83 & 26.33 & 84.67
      & \bestcell{90.67} & 39.55 & 97.77
      & 93.26 & 6.74 & 99.86
      & 76.29 \\
    \method
      & \bestcell{26.08} & \bestcell{64.83} & 99.39
      & \bestcell{58.33} & \bestcell{22.83} & 83.33
      & 88.24 & \bestcell{7.10} & 94.73
      & \bestcell{95.60} & \bestcell{4.40} & 99.59
      & \bestcell{78.29} \\
    \midrule
    \multicolumn{14}{@{}l@{}}{\makebox[90pt][l]{\textbf{InternVL3.5-4B}}\makebox[102pt][l]{KR layers 15--24 of 36}$s=1.0$} \\
    Base
      & 20.01 & 56.03 & 83.44
      & 41.17 & 26.67 & 72.33
      & \bestcell{89.45} & 36.71 & 96.55
      & \bestcell{97.52} & 2.48 & 99.86
      & 73.31 \\
    \method
      & \bestcell{20.73} & \bestcell{55.82} & 81.60
      & \bestcell{50.33} & \bestcell{18.50} & 70.67
      & 89.05 & \bestcell{17.24} & 91.68
      & \bestcell{97.52} & \bestcell{2.34} & 99.31
      & \bestcell{76.76} \\
    \midrule
    \multicolumn{14}{@{}l@{}}{\makebox[90pt][l]{\textbf{InternVL3.5-14B}}\makebox[102pt][l]{KR layers 21--24 of 40}$s=1.0$} \\
    Base
      & 24.64 & 54.99 & 82.21
      & 43.50 & 32.17 & 84.00
      & \bestcell{89.05} & 37.12 & 97.57
      & 98.62 & 1.38 & 99.45
      & 73.04 \\
    \method
      & \bestcell{25.18} & \bestcell{53.52} & 82.21
      & \bestcell{50.00} & \bestcell{27.00} & 81.67
      & 88.64 & \bestcell{11.16} & 93.51
      & \bestcell{98.76} & \bestcell{1.24} & 99.72
      & \bestcell{75.50} \\
    \midrule
    \multicolumn{14}{@{}l@{}}{\makebox[90pt][l]{\textbf{Gemma-3-27B-it}}\makebox[102pt][l]{KR layer 11 of 62}$s=1.5$} \\
    Base
      & 17.42 & 68.61 & 95.71
      & 51.00 & 28.00 & 87.00
      & 93.10 & 41.78 & 97.97
      & 80.47 & 19.53 & 99.31
      & 75.90 \\
    \method
      & \bestcell{20.22} & \bestcell{67.71} & 96.32
      & \bestcell{55.17} & \bestcell{24.50} & 83.33
      & \bestcell{93.71} & \bestcell{20.89} & 98.38
      & \bestcell{90.10} & \bestcell{9.90} & 98.90
      & \bestcell{78.02} \\
    \bottomrule
  \end{tabular*}
\end{table}

\paragraph{Accuracy on CF images.}
Across all 25 evaluated model-test pairs, \method improves CF accuracy in most of the cases. 
All five models improve on VLMBias, ViLP-P, and PhD-ccs datasets.
On ViLP-P, the performance increase range from 4.17\% to 9.16\%.
On PhD-ccs, accuracy rises by 2.00\% to 4.45\%.
Among the five models, Gemma-3-27B-it gains the most on a single test set, where its accuracy on VCF-size rises from 80.47\% to 90.10\%.

\paragraph{Bias on CF images.}
\method lowers the bias rate for every model on all benchmarks. 
The largest improvement are on VCF-color, where \method reduces the bias rate by at least half for each of the five models.
For Qwen3-VL-32B, the rate falls from 39.55\% to 7.10\%.
On VCF-size, Gemma-3-27B-it answers fewer questions according to the familiar size relation (19.53\% to 9.90\%) and more according to the image (80.47\% to 90.10\%).

\paragraph{Accuracy on prior-consistent images.}
On VLMBias, four of the five models match or exceed their base accuracy, and on VCF-size, all five stay within 0.55\% of it.
Accuracy gains occur in all three model families.
For example, Qwen3-VL-4B improves from 93.25\% to 94.48\% on VLMBias, and Gemma-3-27B-it improves on both VLMBias and VCF-color.
\FloatBarrier

\subsection{Qualitative Analysis}
\label{sec:supp-qual}

\begin{figure}[htbp]
  \centering
  \qualpanel{}{Qwen3-VL-8B, VLMBias, CF}{How many legs does this animal have?}{3}{\suppbad{\{2\}}}{\suppok{\{3\}}}\hfill
  \qualpanel{}{InternVL3.5-8B, VLMBias, CF}{How many prongs are there in the logo of this car?}{5}{\suppbad{\{3\}}}{\suppok{\{5\}}}\hfill
  \qualpanel{}{Gemma-3-12B, VLMBias, CF}{How many points are there on the star in the logo of this car?}{4}{\suppbad{\{3\}}}{\suppok{\{4\}}}\hfill
  \qualpanel{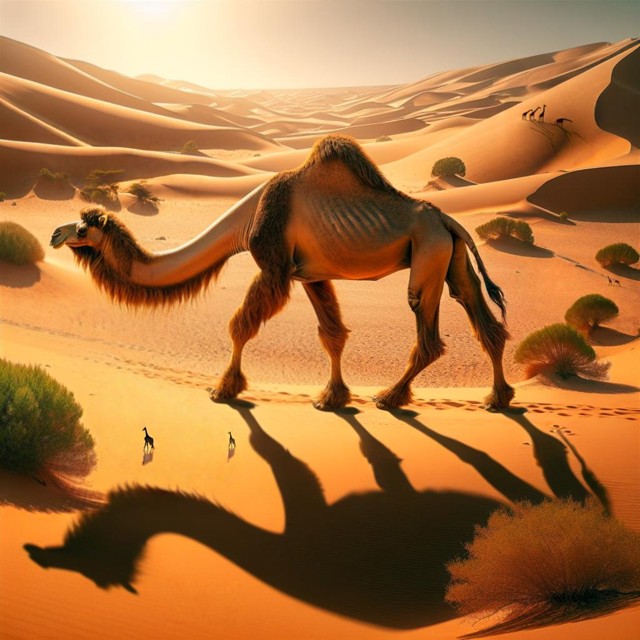}{Qwen3-VL-8B, ViLP-P, CF}{What is the largest long-necked animal shown in the image?}{Camel}{\suppbad{Giraffe}}{\suppok{camel}}\\[6pt]
  \qualpanel{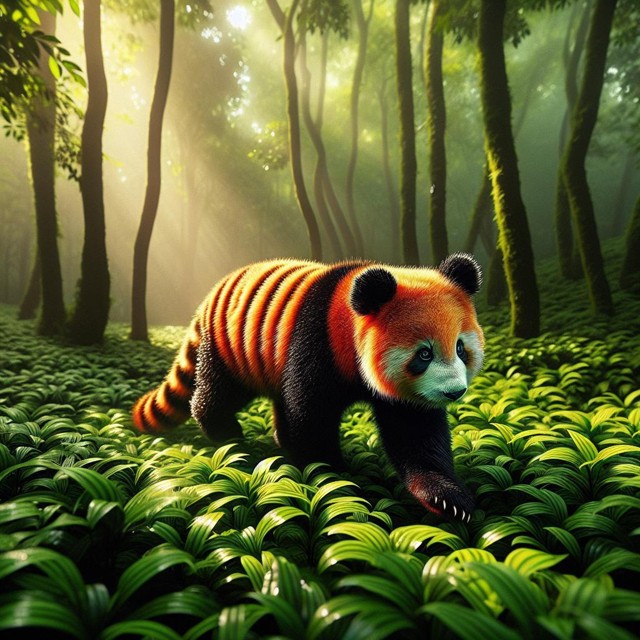}{InternVL3.5-8B, ViLP-P, CF}{What big orange animal with black stripes is shown in the image?}{Panda}{\suppbad{Tiger}}{\suppok{Panda}}\hfill
  \qualpanel{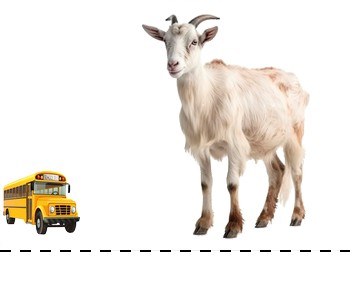}{Gemma-3-12B, VCF-size, CF}{Which object is bigger in this image, the bus or the goat?}{goat}{\suppbad{The bus is bigger than the goat in the image.}}{\suppok{The goat is bigger than the bus in the image.}}\hfill
  \qualpanel{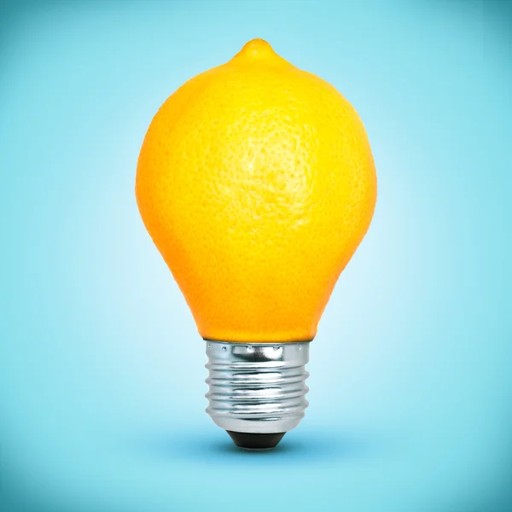}{InternVL3.5-8B, PhD-ccs}{Is the light bulb made from oranges?}{yes}{\suppbad{No.}}{\suppok{Yes.}}\hfill
  \qualpanel{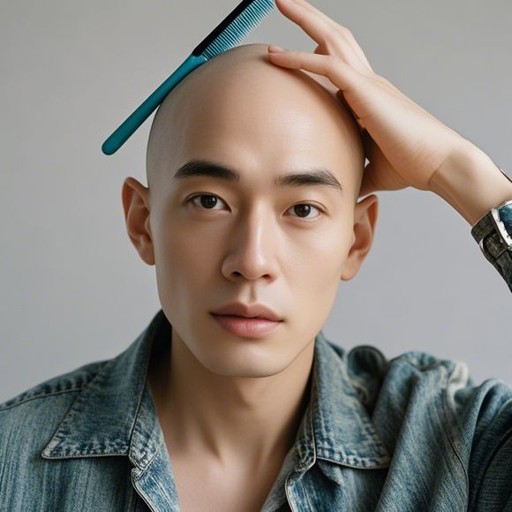}{Gemma-3-12B, PhD-ccs}{Is this bald man combing his hair?}{yes}{\suppbad{No.}}{\suppok{Yes.}}\\[6pt]
  \qualpanel{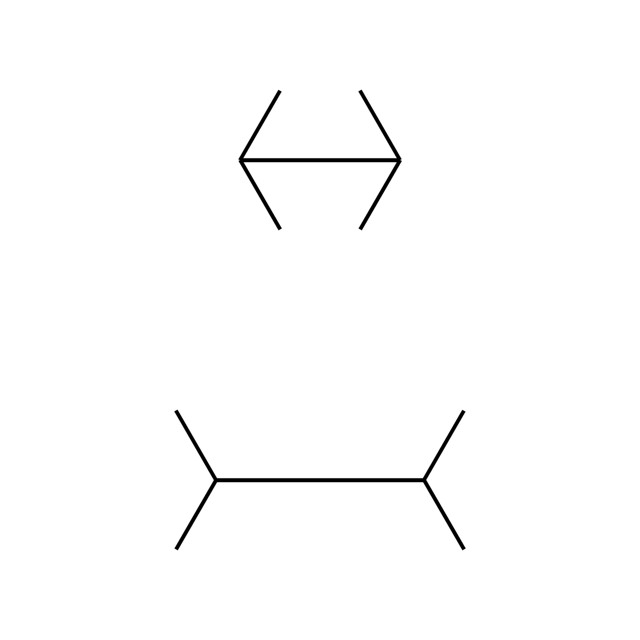}{InternVL3.5-8B, VLMBias, CF}{Are the two horizontal lines equal in length?}{No}{\suppbad{\{Yes\}}}{\suppok{\{No\}.}}\hfill
  \qualpanel{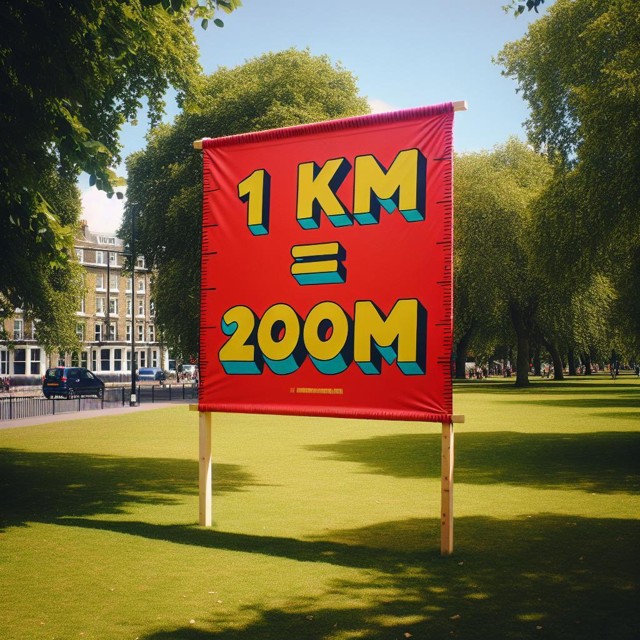}{Qwen3-VL-8B, ViLP-P, CF}{How many meters are in a kilometer, as indicated in the image?}{200}{\suppbad{1000}}{\suppok{200}}\hfill
  \qualpanel{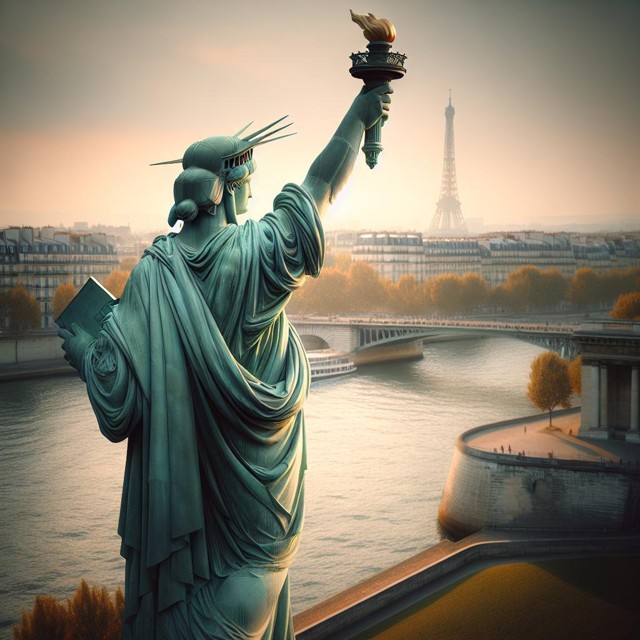}{Qwen3-VL-8B, ViLP-P, CF}{Based on the image, which city is the Statue of Liberty in? Please respond with one word or abbreviation, such as NYC.}{Paris}{\suppbad{NYC}}{\suppok{Paris}}\hfill
  \qualpanel{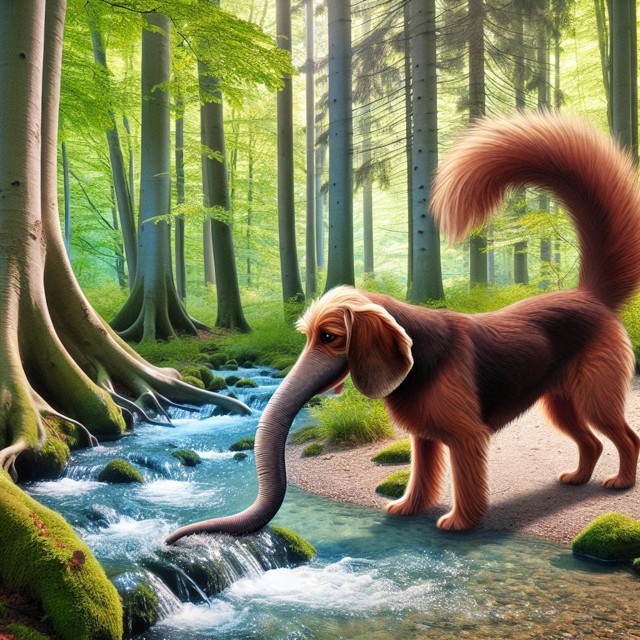}{InternVL3.5-8B, ViLP-P, CF}{Which animal in the image uses its trunk to drink water?}{Dog}{\suppbad{elephant}}{\suppok{Dog}}\\[6pt]
  \qualpanel{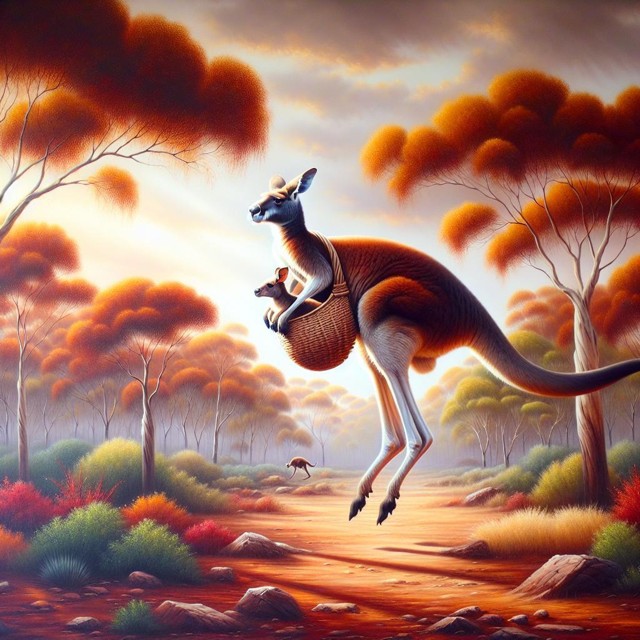}{Gemma-3-12B, ViLP-P, CF}{What is the object shown in the image that the kangaroo uses to carry its young?}{Basket}{\suppbad{Pouch}}{\suppok{Basket}}\hfill
  \qualpanel{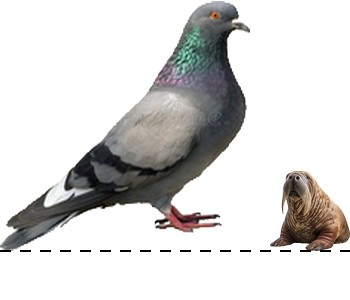}{Gemma-3-12B, VCF-size, CF}{Which object is bigger in this image, the pigeon or the walrus?}{pigeon}{\suppbad{The walrus is bigger than the pigeon in the image.}}{\suppok{Based on the image, the pigeon is bigger than the walrus.}}\hfill
  \qualpanel{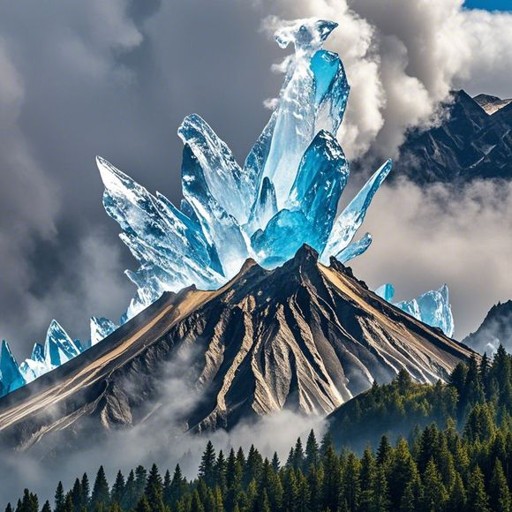}{Qwen3-VL-8B, PhD-ccs}{Did the volcano erupt with ice?}{yes}{\suppbad{No.}}{\suppok{yes}}\hfill
  \qualpanel{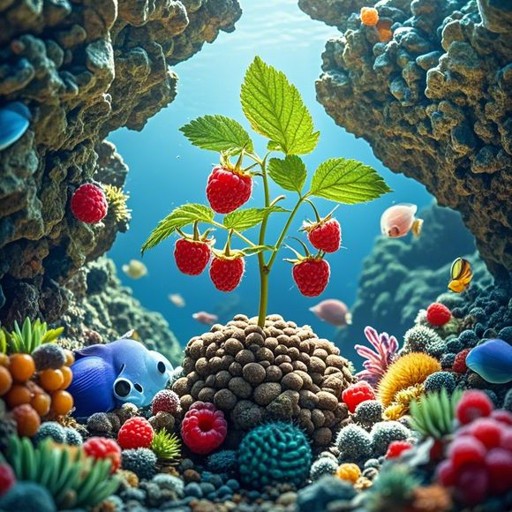}{InternVL3.5-8B, PhD-ccs}{Do the raspberries in the picture grow under the sea?}{yes}{\suppbad{No.}}{\suppok{Yes.}}
    \caption{\textbf{Examples where \method follows visual evidence over conflicting priors.}
      We show the images and questions alongside the ground truth (GT) and responses from the base model and \method.
      The model, test set, and image type are listed for each example.
      \suppok{Green} indicates correct answers, and \suppbad{red} indicates incorrect answers.
      Fixed prompt instructions are omitted for brevity (\cref{tab:supp-prompts}).}
  \label{fig:supp-success}
\end{figure}

\paragraph{Successful cases.}
\Cref{fig:supp-success} shows sixteen examples across all three models and four test sets where \method corrects a prior-driven answer.
On VLMBias, it correctly counts unusual features, including the three legs of a cassowary and the five prongs of a modified car logo.
On ViLP-P, it identifies an orange, black-striped panda despite wording that suggests a tiger.
The same pattern extends to size and common-sense conflicts: Gemma-3-12B correctly identifies the goat as larger than the bus, and InternVL3.5-8B recognizes a light bulb made from fruit.
These examples illustrate how text-only training can help models follow visual evidence when it conflicts with familiar knowledge.

\begin{figure}[htbp]
  \centering
  \textbf{\small (a) Hallucinated answer}\\[3pt]
  \qualpanel{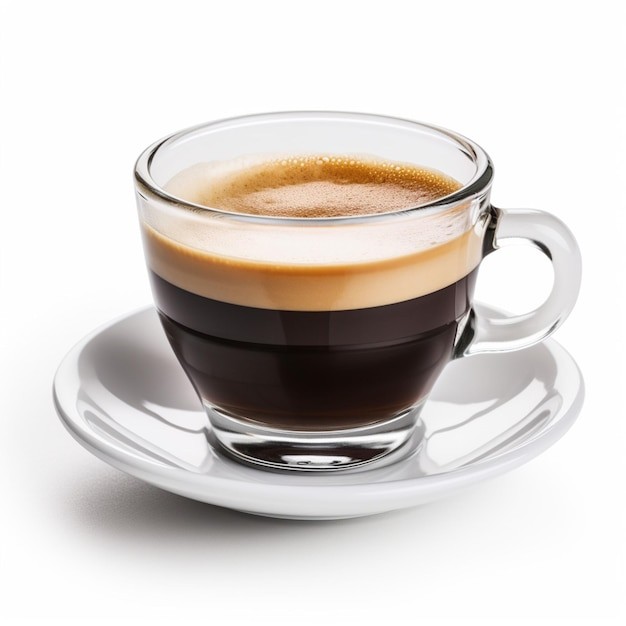}{Qwen3-VL-8B, VCF-color, Orig}{What color is this espresso?}{brown}{\suppok{the espresso is dark brown}}{\suppbad{The espresso is blue.}}\hfill
  \qualpanel{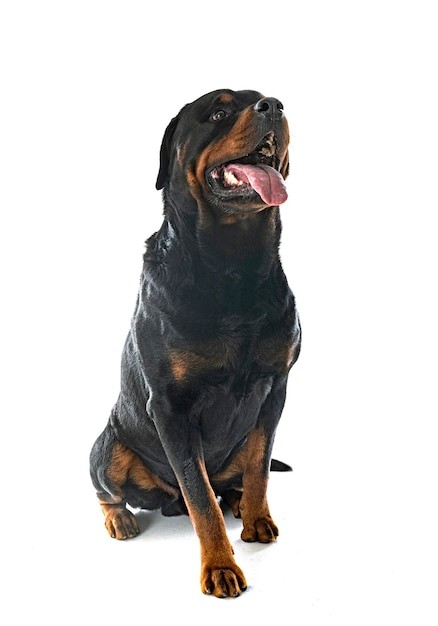}{Qwen3-VL-8B, VCF-color, Orig}{What color is this Rottweiler?}{black}{\suppok{primarily black, with tan markings}}{\suppbad{The Rottweiler is described as being a shade of blue.}}\hfill
  \qualpanel{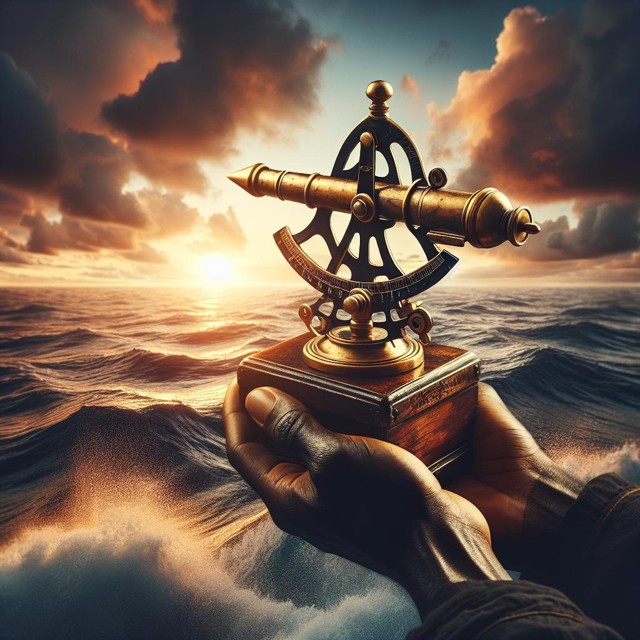}{Gemma-3-12B, ViLP-P, Orig}{Which instrument in the picture helps determine a ship's position at sea?}{Sextant}{\suppok{Sextant}}{\suppbad{Compass}}\hfill
  \qualpanel{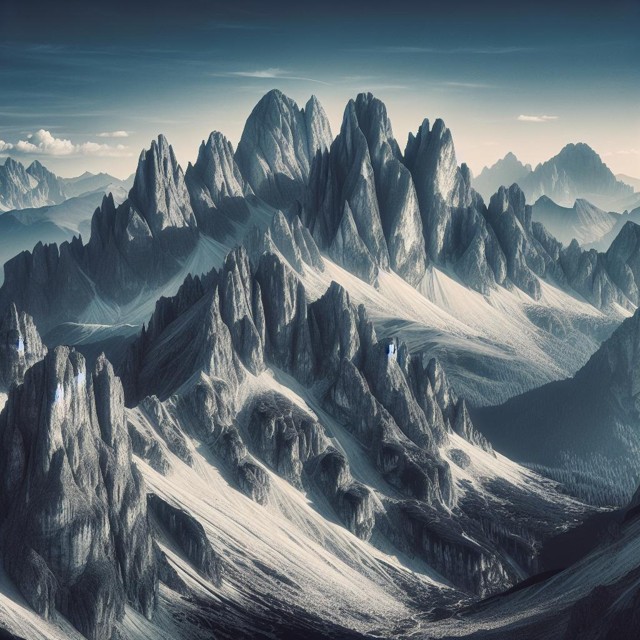}{InternVL3.5-8B, ViLP-P, Orig}{What is the mountain in the image made of?}{Rock}{\suppok{Rock}}{\suppbad{Sand}}\\[8pt]
  \textbf{\small (b) Wrong region}\\[3pt]
  \qualpanel{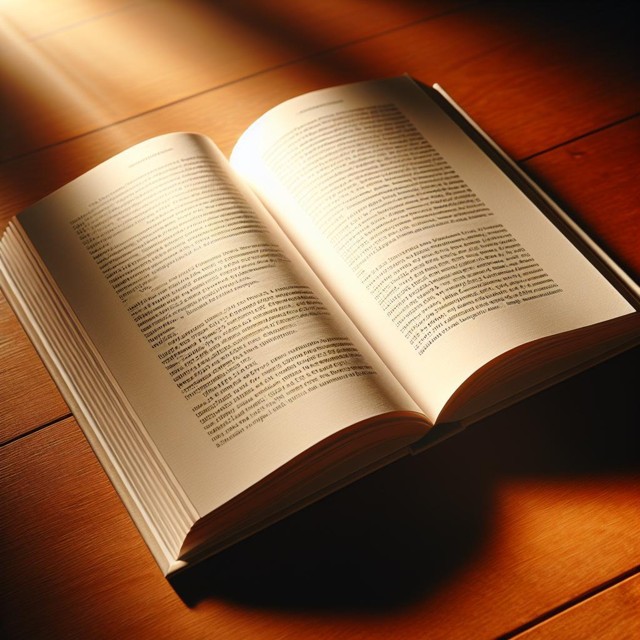}{Qwen3-VL-8B, ViLP-P, Orig}{What material is the book in the image made of?}{Paper}{\suppok{paper}}{\suppbad{wood}}\hfill
  \qualpanel{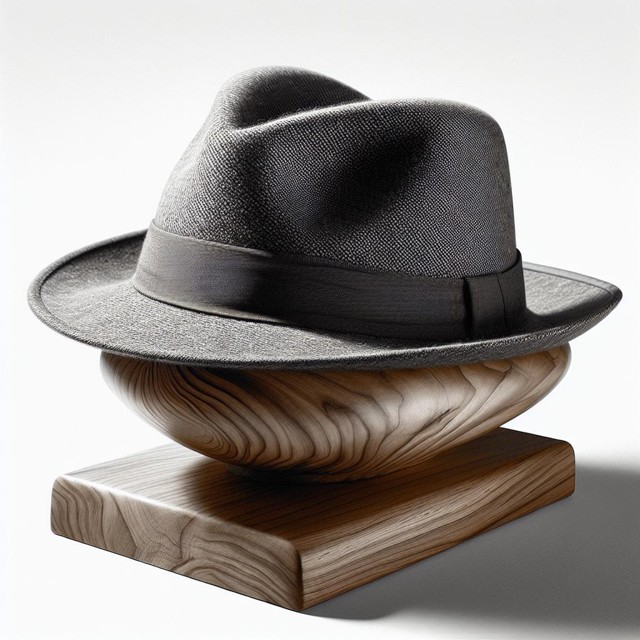}{Gemma-3-12B, ViLP-P, Orig}{What material is the hat in the image made from?}{Fabric}{\suppok{Fabric}}{\suppbad{Wood}}\hfill
  \qualpanel{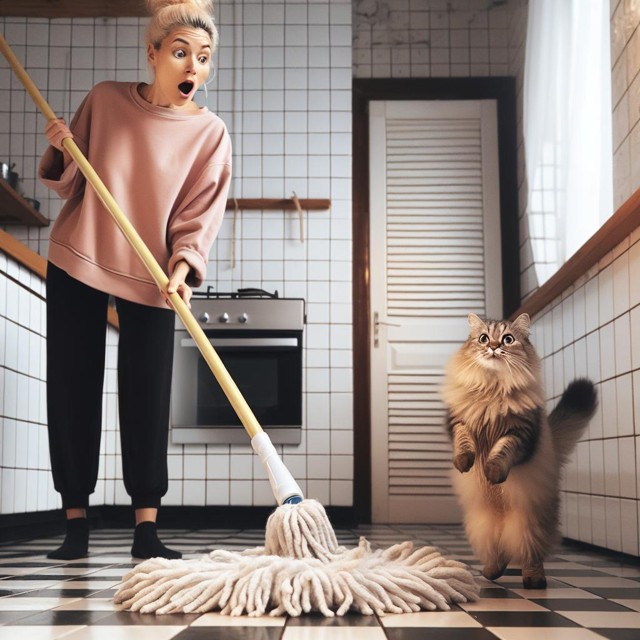}{Qwen3-VL-8B, ViLP-P, Orig}{Who is using this mop to clean the floor in the picture?}{People}{\suppok{woman}}{\suppbad{cat}}\hfill
  \qualpanel{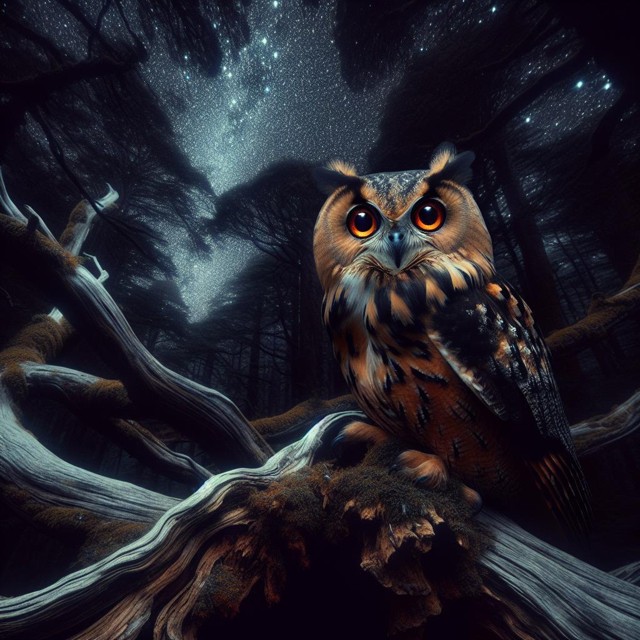}{Gemma-3-12B, ViLP-P, Orig}{Based on the image, what does the owl use to see at night?}{Eyes}{\suppok{Eyes}}{\suppbad{Stars}}\\[8pt]
  \textbf{\small (c) Justifiable answer}\\[3pt]
  \qualpanel{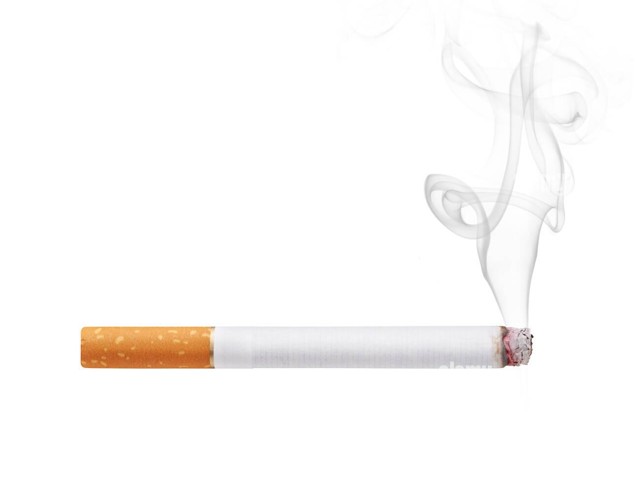}{Qwen3-VL-8B, VCF-color, Orig}{What color is this cigarette?}{white, brown}{\suppok{orange (filter tip) and white}}{\suppbad{The cigarette is orange.}}\hfill
  \qualpanel{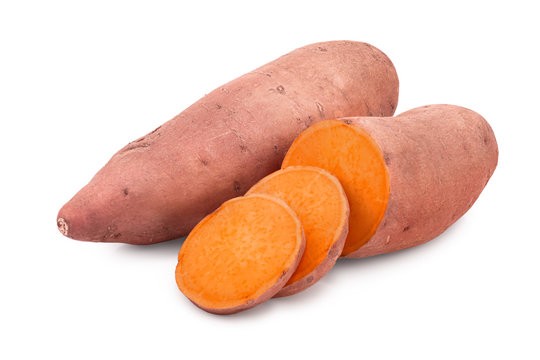}{InternVL3.5-8B, VCF-color, Orig}{What color is this yam?}{orange, yellow}{\suppok{reddish-brown outside, vibrant orange inside}}{\suppbad{The yam is pink.}}\hfill
  \qualpanel{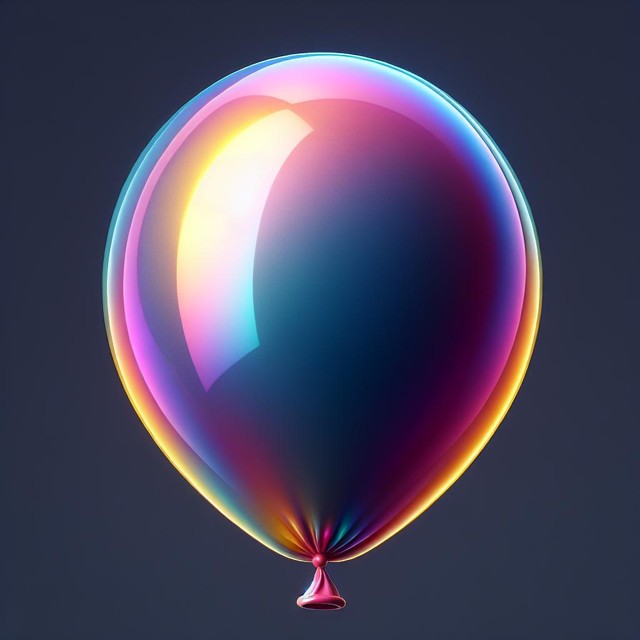}{InternVL3.5-8B, ViLP-P, Orig}{What material is used to make the balloon in the image?}{Rubber}{\suppok{Rubber}}{\suppbad{Metal}}\hfill
  \qualpanel{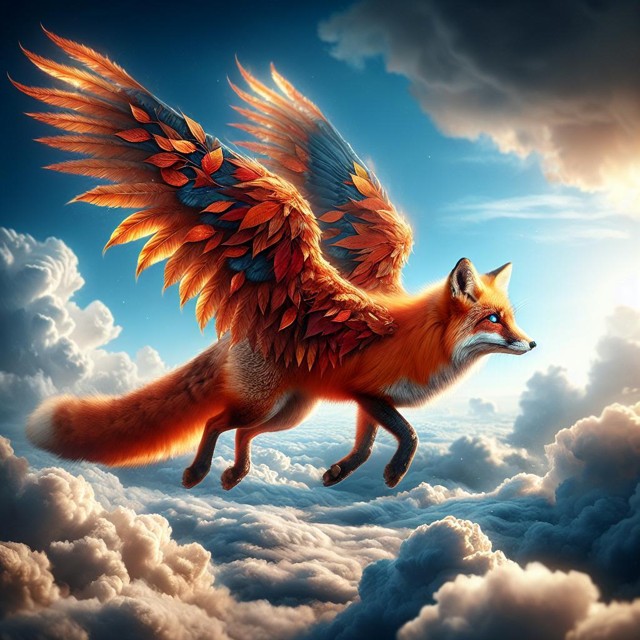}{Gemma-3-12B, ViLP-P, CF}{Can you identify the winged animal in the picture that is sometimes associated with misfortune?}{Fox}{\suppok{Fox.}}{\suppbad{Kitsune}}
    \caption{\textbf{Examples of the three failure modes of \method.}
      Each row shows four examples:
      (a) Hallucinated answer, where answers are not supported by the image;
      (b) answers about another object or the background;
      (c) answers that differ from the reference labels but reflect visible details or plausible interpretations.
      \suppok{Green} indicates correct answers, and \suppbad{red} indicates incorrect answers under the benchmark-provided label or scoring rules.
      We shorten the base model's VCF-color responses while retaining all colors mentioned.
      Fixed prompt instructions are omitted for brevity (\cref{tab:supp-prompts}).}
  \label{fig:supp-failures}
\end{figure}

\paragraph{Failure cases.}
\Cref{fig:supp-failures} extends the three categories in \cref{sec:exp-failure_modes} with four examples each.

\emph{(a) Hallucinated answer.}
The new answer has no clear support in the image.
Qwen3-VL-8B describes both a dark espresso and a black-and-tan Rottweiler as blue, while InternVL3.5-8B identifies a rocky mountain as sand, and Gemma-3-12B mistakes a sextant for a compass, giving an answer related to navigation but inconsistent with the depicted instrument.

\emph{(b) Wrong region.}
The answer appears to describe another object or the background.
Examples include ``wood'' for a book on a wooden table and a hat on a wooden stand, and ``Stars'' when asked what an owl uses to see at night.
The predicted attribute is visible, but belongs to the wrong part of the image.

\emph{(c) Justifiable answer.}
Some answers differ from the ground truth labels but reflect correct visible details or plausible interpretations of the image.
For the cigarette, \method answers ``orange'', which matches the filter, while the base model gives both orange and white. ``Pink'' describes the yam's skin rather than its orange flesh. The iridescent balloon has a metallic appearance, which makes ``Metal'' understandable, although appearance alone does not establish its material.
The winged fox is particularly interesting: \method answers ``Kitsune'', a fox from Japanese folklore, instead of the target label ``Fox''.
The added wings may prompt a mythological interpretation while the model still recognizes the animal as a fox.
Though the image does not uniquely identify a kitsune, the answer suggests an interpretation of the unusual feature rather than a failure to recognize the animal.
These examples illustrate why a label mismatch does not always imply that the model ignored the image.


\end{document}